\documentclass[letterpaper]{article} %
\usepackage{aaai2027} 
\usepackage[hyphens]{url}  %
\usepackage{graphicx} %
\usepackage{natbib}  %
\usepackage{caption} %
\usepackage{newfloat}
\usepackage{listings}
\DeclareCaptionStyle{ruled}{labelfont=normalfont,labelsep=colon,strut=off} %
\usepackage{booktabs}

\usepackage[inline]{enumitem}
\usepackage{bm}
\usepackage{subcaption}
\usepackage{tikz}
\usetikzlibrary{decorations.pathreplacing,calligraphy,patterns}
\usepackage{tikz}
\usetikzlibrary{positioning}
\usetikzlibrary{backgrounds}
\usetikzlibrary{fit}
\usetikzlibrary{automata}
\usetikzlibrary{shapes.geometric}
\usetikzlibrary{decorations.pathreplacing,calligraphy}
\usepackage{amsmath}
\usepackage{amsthm}
\usepackage{thm-restate}
\usepackage{amssymb}
\usepackage{thmtools}
\usepackage{mathtools}
\usepackage[capitalise]{cleveref}
\usepackage[all]{foreign}
\usepackage{forest}
\usepackage{lipsum}
\usepackage[flushleft]{threeparttable}
\usepackage{multirow}
\usepackage{packages/commands} %
\usepackage{packages/graphics} %
\usepackage{packages/logic}    %
\usepackage{packages/symbols}  %
\usepackage{tabularx}
\usepackage{colortbl}
\usepackage{amsfonts}
\usepackage{algorithmic}
\usepackage[ruled,noend,linesnumbered]{algorithm2e}

\newtheorem{theorem}{Theorem}
\newtheorem{definition}{Definition}

\crefname{mycondition}{Condition}{Conditions}

\newcommand{\stdf}[1]{(#1)}

\title{Learning Monitorable Specifications for Early Failure Detection \\ via Robustness-Guided Memetic Search}
\author{
  Andrea Brunello,
  Luca Geatti,
  Angelo Montanari,
  Nicola Saccomanno
}

\affiliations{
  University of Udine, Italy\\
  \{andrea.brunello, luca.geatti, angelo.montanari,
    nicola.saccomanno\}@uniud.it
}

\begin{document}

\maketitle

\begin{abstract}
Early failure detection aims at identifying precursors of system failures early enough to enable corrective intervention. One promising approach is to learn interpretable temporal logic specifications from historical system traces and use them as formal runtime monitors that detect such precursors during system execution, issuing irrevocable verdicts. Existing learning methods, however, treat the formula space as an unstructured combinatorial search problem, 
often ignoring its formal semantic structure. 
To address this limitation, we focus on pure-past Signal Temporal Logic and show that its formulas are naturally organized by relations of generalization and restriction induced by its quantitative semantics, i.e., robustness. We identify a set of structural rewriting rules that transform a formula into a more general or more restrictive one, and prove that these rewritings are sound with respect to these relations. We leverage this theoretical result to develop a memetic formula-learning algorithm that combines evolutionary search with robustness-guided structural refinement, and 
optimization of numerical thresholds and temporal bounds. 
Experiments on three early failure detection benchmarks show that our approach matches or surpasses state-of-the-art F1 scores with reduced search effort, while offering a choice of trade-offs between false alarms and preemptiveness.
\end{abstract}

\section{Introduction}

Failures in safety- and mission-critical systems are rarely instantaneous. They are often preceded by temporal patterns in sensor measurements, whose early recognition may provide enough time for diagnosis or mitigation. Monitoring~\cite{leucker2009brief}---a lightweight runtime verification technique that checks an ongoing system execution against a formally specified property, without requiring a full system model---is a natural fit for this task: it observes a partial \textit{trace}, i.e., the sequence of observations collected so far, and raises an alarm as soon as they justify it. Crucially, a useful monitor should do more than assign a failure label: it should be built around properties that anticipate the failure as early as possible, while remaining stated in a form that a domain expert can inspect. Signal Temporal Logic ($\mathsf{STL}$)~\cite{formats/MalerN04} is well suited to encode such properties. Its quantitative semantics (named \textit{robustness}) measures if a trace satisfies a formula and also the extent to which it does so, while the formula itself provides an intuitive description of the detected temporal behavior.

Recently, approaches have been proposed to learn $\mathsf{STL}$ formulas from historical system traces for runtime monitoring with formal guarantees. Specifically, \citet{DBLP:conf/ijcai/BrunelloGMS24,DBLP:conf/ecai/BrunelloGMS25,DBLP:conf/aaai/BrunelloGMS26} generate only properties within the \emph{pure past safety fragment} of \STL (\GppSTL), showing that all formulas in that fragment are \emph{monitorable} and (for discrete traces) expressively \textit{complete} w.r.t. all \STL safety languages.

However, 
all such approaches share a common, critical limitation: $\mathsf{STL}$ formulas are learned from data by solving a difficult combinatorial search problem. A learner based on an evolutionary algorithm chooses the formula structure, 
its variables, numerical thresholds, and temporal bounds. While evolutionary algorithms are attractive because they can jointly explore these heterogeneous choices, their standard search operators are semantically blind to \STL semantics; e.g., a random 
mutation may make a formula either easier or harder to satisfy, irrespective of whether the pre-mutation individual misses failure traces or wrongly triggers on fault-free ones. The search thus discards potentially useful information 
available in the quantitative semantics of $\mathsf{STL}$.

The present work addresses precisely this gap. We show that
pure-past Signal Temporal Logic ($\mathsf{ppSTL}$) formulas are naturally
organized by robustness-induced relations of generalization and
restriction: for instance, $\mathsf{O}(\phi)$ (\emph{once} $\phi$) is
more general than $\mathsf{H}(\phi)$ (\emph{historically} $\phi$), since
traces that satisfy $\mathsf{H}(\phi)$ satisfy $\mathsf{O}(\phi)$ as well.
We
formalize this intuition by introducing a robustness preorder over
$\mathsf{ppSTL}$ formulas: a formula $\phi_1$ is at least as restrictive
as a formula $\phi_2$ whenever its robustness never exceeds that of
$\phi_2$, regardless of the trace or time instant considered. Building
on this preorder, we identify a set of structural rewriting rules that
transform a formula into a more general or more restrictive one, and
prove that these rewritings are sound, in the sense that they always move
formulas in the intended semantic direction.

We then integrate these notions within a novel memetic algorithm for $\mathsf{ppSTL}$ formula extraction from historical system traces, using robustness not only to score formula candidates, but also to determine how they should change. If a formula's robustness on failure traces is too low, it is generalized via a suitable rewriting; if its robustness on good traces is too high, it is restricted. Each rewriting is thus a structurally targeted repair with a guaranteed semantic direction. This is complemented by derivative-free optimization of thresholds and temporal bounds, alongside traditional mutation and crossover operators. 
Ultimately, the extracted formulas are expressed in \GppSTL  
and monitored online to perform preemptive
failure detection. 
Overall, we:
\begin{itemize}[leftmargin=*]
  \item identify a set of sound structural rewriting rules for $\mathsf{ppSTL}$ formulas that transform a formula into a more general or more restrictive one according to the desired robustness, and prove that every rewriting moves a formula in the intended direction of the robustness preorder;
  \item introduce a memetic algorithm for $\mathsf{ppSTL}$ learning that
uses class-specific robustness margins to select sound generalization or
restriction repairs, alongside mutation, crossover, and numerical
optimization;
  \item test our algorithm on three 
  early failure-detection benchmarks, measuring classification accuracy and preemption; an ablation study assesses the contributions of robustness-guided refinement and numerical optimization.
\end{itemize}

Results on three early failure detection benchmarks show that our semantics-guided search attains F1 scores matching or exceeding those of state-of-the-art methods under substantially smaller search budgets. In addition, different configurations offer alternative balances between false alarms and preemptiveness, supporting the choice of a trade-off suited to the application.

Code and data are publicly released to support reproducibility and facilitate the adoption of our framework; see Appendix~\ref{app:reprod}.

\section{Preliminaries}

In this section, we introduce: 
\STL over finite traces,
safety fragment of \STL, and monitoring.

\subsection{Signal Temporal Logic}
\label{sub:ppstl}

In this work we restrict our attention to
\emph{finite, discrete} traces. Let $\bar{x} = \seq{x_1,\dots,x_n}$, $n\ge 0$, be
a sequence of variables each with domain $\R$. The syntax of
\emph{Signal Temporal Logic} is defined as follows~\cite{formats/MalerN04}.

\begin{definition}[Signal Temporal Logic]
\label{def:STL:syntax}
  Formulas $\phi$ of \emph{Signal Temporal Logic} (\STL) are inductively
  defined as follows:
  \begin{align*}
    \phi \coloneqq 
      \top                      \choice
      \mathcal{A}               \choice
      \ltl{! \phi}              \choice 
      \ltl{\phi || \phi}        \choice
      \ltl{X \phi}              \choice
      \ltl{\phi U_I \phi}       \choice
      \ltl{Y \phi}              \choice
      \ltl{\phi S_I \phi}
  \end{align*}
  where $\mathcal{A} = \set{f_z(\bar x) \ge c_z \suchthat z\ge 0}$ such
  that, for each $z\ge 0$, $f_z : \R^n \to \R$ is a linear arithmetic
  function and $c_z \in \R$. Also, we require $I$ to be an interval
  of the form $[a,b]$ or $[a,\infty)$, where $a,b \in \N$, with $a \le b$.
\end{definition}

Formulas of the form $f_z(\bar x) \ge c_z$ are called \emph{atomic formulas}.
Modalities $\ltl{U_I}$ and $\ltl{S_I}$ are respectively called \emph{until} and
\emph{since}. The standard shortcut operators are:
   \emph{eventually}: $\ltl{F_I \phi \coloneqq \true U_I \phi}$;
  \emph{globally}: $\ltl{G_I \phi \coloneqq ! F_I ! \phi}$;
  \emph{release}: $\ltl{\phi_1 R_I \phi_2 \coloneqq !(!\phi_1 U_I
    !\phi_2)}$;
  \emph{tomorrow}: $\ltl{X \phi \coloneqq F_{[1,1]} \phi}$;
  \emph{once}: $\ltl{O_I \phi \coloneqq \true S_I \phi}$;
  \emph{historically}: $\ltl{H_I \phi \coloneqq ! O_I ! \phi}$;
   \emph{triggers}: $\ltl{\phi_1 T_I \phi_2 \coloneqq !(!\phi_1 S_I
    !\phi_2)}$;
  \emph{yesterday}: $\ltl{Y \phi \coloneqq O_{[1,1]} \phi}$.

For $I = [0,\infty)$, we define $\ltl{U}_I$ (resp., $\ltl{S_I}$) as
\emph{unbounded}, and denote them simply as $\ltl{U}$ (resp., $\ltl{S}$);
otherwise, they are considered \emph{bounded}. This convention similarly applies
to the other operators. Modalities $\ltl{X}$, $\ltl{U}_I$, and all their derived
shorthand notations are referred to as \emph{future modalities}, whereas
$\ltl{Y}$, $\ltl{S}_I$, and their related shorthand notations are referred
to as \emph{past modalities}. The set of all Signal Temporal Logic
formulas is denoted by \STL.
The \emph{pure past fragment of} \STL, denoted by \ppSTL, is the set of
\STL formulas devoid of future operators.
The \emph{size of $\phi$}, denoted by $|\phi|$, is defined as the number of
symbols in $\phi$.

A \emph{state} $s \in \R^n$ represents the $n$ values $d_1, \dots, d_n$
associated with the variables $x_1, \dots, x_n$, respectively.
A \emph{trace} $\sigma$ is a \emph{finite} (and nonempty)
sequence of such states.  
We denote by $(\R^n)^+$ the set of all
finite and nonempty traces. Moreover, we define $(\R^n)^* \coloneqq (\R^n)^+ \cup \epsilon$, where $\epsilon$ is the \emph{empty trace}.
We represent $\sigma$ as the sequence
$\langle s_0, s_1, \dots \rangle$. The length of $\sigma$,
denoted $|\sigma|$, is the number of states in $\sigma$. For
any $0 \leq i < |\sigma|$, $\sigma_{[0, i]}$ denotes the prefix of $\sigma$
up to and including position $i$. Additionally, for any $\sigma,\sigma' \in (\R^n)^*$, the concatenation of $\sigma'$ to $\sigma$ is denoted by $\sigma \cdot \sigma'$. 
A \emph{language} $\lang$ is a set of traces.

\paragraph{Quantitative semantics of \STL over finite traces}
Let $\phi$ be an \STL formula with variables $\bar{x}
= \seq{x_1,\dots,x_n}$, let $\sigma \in (\R^n)^+$ be a trace, and let $0\le
i < |\sigma|$ be a position. We adopt the conventions $\min\emptyset=+\infty$ and $\max\emptyset=-\infty$. We define the \emph{robustness of $\phi$ over
$\sigma$ at position $i$}, denoted as $\rho(\phi,\sigma,i)$, inductively as
follows:
\begin{itemize}[leftmargin=*]
  \item $\rho(\top,\sigma,i) = +\infty$;
  \item $\rho(f(\bar x) \ge c,\sigma,i) = f(s_i) - c$;
  \item $\rho(\lnot \phi,\sigma,i) = - \rho(\phi,\sigma,i)$;
  \item $\rho(\phi_1 \lor \phi_2,\sigma,i)
    = \max\{\rho(\phi_1,\sigma,i),\rho(\phi_2,\sigma,i)\}$;
\end{itemize}
For convenience we define, 
$J^\sigma_+(a,b,i)=\set{j \suchthat i+a \leq j \leq i+b \; \land \; j < |\sigma|}$ and $J^\sigma_-(a,b,i)=\set{j \suchthat i-b \leq j \leq i-a \; \land j \; \geq 0}$.
Then\footnote{Note that if $|J^\sigma_-(a,b,i)|=\emptyset$ or $|J^\sigma_+(a,b,i)|=\emptyset$, both $\ltl{S}$ and $\ltl{U}$ operators result in $\max\emptyset=-\infty$.}:
\begin{itemize}
  \item $\rho(\ltl{X \phi_1},\sigma,i) =
    \begin{cases}
      \rho(\phi_1,\sigma,i+1) &  i<|\sigma| -1 \\
      -\infty & \mbox{otherwise}
    \end{cases}$
  \item $\rho(\ltl{\phi_1 U_{[a,b]} \phi_2},\sigma,i) = \\
     \displaystyle\max_{
      j \in J^\sigma_+(a,b,i)
      }
      \min\set{\rho(\phi_2,\sigma,j), 
      \min_{k\in [i,j)}\rho(\phi_1,\sigma,k)
      }
    $
  \item $\rho(\ltl{Y \phi_1},\sigma,i) =
    \begin{cases}
      \rho(\phi_1,\sigma,i-1) & \mbox{if } i>0 \\
      -\infty & \mbox{otherwise}
    \end{cases}$
  \item $\rho(\ltl{\phi_1 S_{[a,b]} \phi_2},\sigma,i) = \\
    \displaystyle\max_{
      j \in J^\sigma_-(a,b,i)
      } \min\set{\rho(\phi_2,\sigma,j), 
      \min_{k\in (j,i]}\rho(\phi_1,\sigma,k)
      }
    $
\end{itemize}

\paragraph{Qualitative semantics of \STL over finite traces}
Given a \STL formula $\phi$ with variables $\bar{x}
= \seq{x_1,\dots,x_n}$, a trace $\sigma \in (\R^n)^+$, and a position $i$,
with $0\le i<|\sigma|$, the Boolean, qualitative semantics of \STL is
defined according to $\rho(\phi,\sigma,i)$. Formally, we say
that \emph{$\sigma$ satisfies $\phi$ at position $i$}, denoted by
$\sigma,i\models\phi$, iff the following holds:
\begin{align*} 
    \sigma,i \models \phi \iff \rho(\phi,\sigma,i) \geq 0
\end{align*}

Formulas of \STL are interpreted at the \emph{first} position of a trace
$\sigma$: we say that \emph{$\sigma$ is a model of the \STL formula $\phi$}
(written $\sigma \models \phi$) iff $\sigma,0 \models \phi$. The language
of a \STL formula $\phi$, denoted with $\lang(\phi)$, is the set of its
models, and is formally defined as follows.

\begin{definition}[Language of an \STL formula]
\label{def:STL:omega:language}
  Given an \STL formula $\phi$ with variables $x_1,\dots,x_n$, \emph{the
  language of $\phi$}, denoted by $\lang(\phi)$, is the language
  $\set{\sigma \in (\R^n)^+ \suchthat \sigma \models \phi}$.
\end{definition}

For every formula $\phi$ of \ppSTL, we interpret $\phi$ at the \emph{last}
time point of a finite trace. The language of $\phi$ is thus defined as:
$
  \lang(\phi) = \set{\sigma \in (\R^n)^+ \suchthat
  \sigma,|\sigma|-1 \models \phi} .
$

\paragraph{Safety fragment of $\boldsymbol{\mathsf{STL}}$.}
We will concentrate on desired properties of a
system written within the safety fragment
of \STL, denoted \GppSTL, which is defined as the set of formulas of the
form $\ltl{G}(\psi)$, where $\psi \in \ppSTL$~\cite{DBLP:conf/ijcai/BrunelloGMS24}. Safety
properties play a central role in the verification of critical cyber-physical systems, and intuitively express the fact that ``\emph{something bad never happens}'', such as a sensor exceeding a specified temperature threshold.

\subsection{Monitoring}
\label{sub:monitoring}
Monitoring is a runtime verification
technique~\cite{leucker2009brief} which consists of automatically generating a monitor from a logic formula, to
analyze a system's execution either online (at runtime) or offline (e.g., by
processing the system's logs). The monitor outputs either an inconclusive
result (denoted by \textit{?}) or a definitive verdict: a violation (resp.,
satisfaction) if all possible continuations of the observed execution are
bad (resp., good).

\begin{definition}
We define a monitor for a language
$\lang\subseteq (\R^n)^+$ as a function $\mon_{\lang} : (\R^n)^+ \to
\set{\top,\bot,\textit{?}}$ such that, for all $\sigma \in (\R^n)^+$,
\begin{align*}
  \mon_{\lang}(\sigma) \coloneqq
  \begin{cases}
    \top \mbox{ iff } \forall \sigma' \in (\R^n)^* : \sigma\cdot\sigma' \in \lang \\
    \bot \mbox{ iff } \forall \sigma' \in (\R^n)^* : \sigma\cdot\sigma' \not\in \lang \\
    \textit{?} \mbox{ otherwise}
  \end{cases}
\end{align*}
\end{definition}

Given an \STL formula $\phi$, we 
denote with $\mon_\phi$ the monitor 
$\mon_{\lang(\phi)}$.
When the monitor returns $\top$, then all continuations are good
with respect to the property $\phi$. 
If the
monitor returns $\bot$, then there has been an irremediable
violation of $\phi$: this is the case of safety properties.

Not all \STL formulas are monitorable. For example, the \STL formula
$\ltl{F G(x> 0)}$ is \emph{not} monitorable.
However, all safety properties are \emph{negatively monitorable} \cite{DBLP:conf/ijcai/BrunelloGMS24} in the sense that, for
every trace $\sigma$, there exists at least one continuation $\sigma'$ such
that  $\mon_\phi(\sigma \cdot \sigma') = \bot$.

The classical approach to monitoring~\cite{leucker2009brief,bauer2011runtime}
involves automatically constructing, from a temporal formula $\phi$, a deterministic
automaton for the good prefixes of $\phi$ and one for the bad prefixes of
$\phi$. In this work, we instead follow the simpler \textit{trace-checking}
approach, i.e., directly evaluating whether a given finite execution trace
satisfies the formula. As shown by~\citet{DBLP:conf/ecai/BrunelloGMS25}, this
is equivalent to monitoring for all formulas in \GppSTL.

\section{Robustness-based generalization and restriction of $\mathsf{ppSTL}$ formulas}
\label{sec:robops}

Here, we formalize the intuition, sketched in the introduction,
that $\mathsf{ppSTL}$ formulas are 
organized by relations of
generalization and restriction, and we introduce a set of structural
rewriting rules that are sound with respect to these relations. 

\subsection{A robustness preorder over $\mathsf{ppSTL}$}

We formalize the notions of generalization and restriction by comparing the
robustness of formulas over all traces.

\begin{definition}[Robustness preorder]
Let $\phi_1,\phi_2\in\ppSTL$ be formulas over the same variables. We say
that $\phi_1$ is \emph{at least as restrictive as} $\phi_2$, written
$\phi_1\preceq\phi_2$, iff
$
\rho(\phi_1,\sigma,i)\le\rho(\phi_2,\sigma,i)
$
for every trace $\sigma\in(\mathbb{R}^n)^+$ and every position
$0\le i<|\sigma|$.
\end{definition}

Intuitively, the relation $\phi_1\preceq\phi_2$ means that $\phi_1$ is
never easier to satisfy than $\phi_2$: whenever $\phi_1$ is satisfied on a
trace, so is $\phi_2$, with robustness at least as large. Then,
$\phi_2$ is called a \emph{generalization} of $\phi_1$, whereas
$\phi_1$ is a \emph{restriction} of $\phi_2$. 
As an example, for any formula
$\phi\in\ppSTL$, $\ltl{H\phi}\preceq\ltl{O\phi}$.

The relation $\preceq$ is a preorder, being reflexive and transitive.
Note that it is not antisymmetric, since syntactically different formulas
may induce the same robustness. For example, for every
$\phi\in\ppSTL$, $\rho(\phi,\sigma,i)=\rho(\ltl{\phi \vee \phi},\sigma,i)$
holds for every trace $\sigma$ and every position $i$. Hence,
$\phi\preceq\ltl{\phi \vee \phi}$ and $\ltl{\phi \vee \phi}\preceq\phi$, although the two
formulas are syntactically distinct. 

\subsection{Structural rewriting rules}
\label{sub:rewritings}

We identify a set of 
rewriting rules
$\mathcal{R}=\mathcal{R}^{\uparrow}\cup\mathcal{R}^{\downarrow}$ over
$\ppSTL$ formulas. A rule
$r\in\mathcal{R}^{\uparrow}$ (\emph{generalization rewriting}),
transforms a formula $\phi$ into a formula $\phi'$
(denoted with \mbox{$\phi\mapsto_r\phi'$}) such that $\phi\preceq\phi'$.
Conversely, a rule
$r\in\mathcal{R}^{\downarrow}$ (\emph{restriction rewriting})
transforms $\phi$ into a formula $\phi'$ such that
$\phi'\preceq\phi$.

The rewriting rules $\mathcal{R}$ are reported in
Table~\ref{tab:rewritings}. As we will see in Section~\ref{sub:memetic_extraction}, in our formula-learning memetic algorithm, these rules are used to perform a single local refinement step of a formula, based on its robustness. 

Three design choices deserve further discussion. First, the rewriting system
is not designed to be complete with respect to the robustness preorder. Its
purpose is not to generate every possible restriction or generalization of
a formula, but to provide a set of correct, semantics-guided
transformations that move candidate formulas in a predictable direction.

Second, the rewritings operate exclusively on the logical structure of
formulas. Predicate thresholds and temporal bounds are deliberately left
unchanged, with the sole exception of bounds introduction, and in our memetic approach are optimized
independently by a 
local numerical optimization procedure. This separation
decouples structural refinement from parameter tuning, allowing each
optimization component to focus on a different aspect of the search space.

Third, the rewriting system is not minimal: some rules can
be derived by composing others. For example, the rewriting
$\ltl{H}\phi\mapsto \ltl{O}\phi$ can be obtained by composing
$\ltl{H}\phi\mapsto\phi$ with $\phi\mapsto \ltl{O}\phi$, using the transitivity of
$\preceq$. This redundancy is again intentional: because each local
refinement applies only a single rewriting, including derivable rules
explicitly increases the set of formulas reachable in one step.

\begin{table}[t]
\centering
\small
\begin{tabular}{ll|ll}
\hline
\multicolumn{2}{c|}{\textbf{Generalization rewritings $\mathcal{R}^{\uparrow}$}} & \multicolumn{2}{c}{\textbf{Restriction rewritings $\mathcal{R}^{\downarrow}$}} \\ \hline
Original                             & Rewriting                                 & Original                                & Rewriting                            \\ \hline
$\phi$                               & $\phi\lor\psi$                            & $\phi_1\lor\phi_2$                      & $\phi_i,\ i\in\{1,2\}$               \\
$\phi_1\land\phi_2$                  & $\phi_i,\ i\in\{1,2\}$                    & $\phi$                                  & $\phi\land\psi$                      \\
$\phi_1\land\phi_2$                  & $\phi_1\lor\phi_2$                        & $\phi_1\lor\phi_2$                      & $\phi_1\land\phi_2$                  \\
$\phi_1\land\phi_2$                  & $\phi_1\rightarrow\phi_2$                 & $\phi_1\rightarrow\phi_2$               & $\phi_1\land\phi_2$                  \\
$\phi$                               & $\psi\rightarrow\phi$                     & $\phi_1\rightarrow\phi_2$               & $\{\lnot\phi_1, \phi_2\}$                             \\
$H\phi$                              & $\phi$                                    & $\phi$                                  & $H\phi$                              \\
$\phi$                               & $O\phi$                                   & $O\phi$                                 & $\phi$                               \\
$H\phi$                              & $O\phi$                                   & $O\phi$                                 & $H\phi$                              \\
$\phi S\psi$                         & $O\psi$                                   & $O\phi$                                 & $\psi S\phi$                         \\
$H\phi$                              & $H_I\phi$                                 & $H_I\phi$                               & $H\phi$                              \\
$O_I\phi$                            & $O\phi$                                   & $O\phi$                                 & $O_I\phi$                            \\
$\phi S_I\psi$                       & $\phi S\psi$                              & $\phi S\psi$                            & $\phi S_I\psi$                       \\
$\phi S_I\psi$                       & $O_I\psi$                                   & $O_I\phi$                               & $\psi S_I\phi$                       \\
$\phi$                     & $O_{[0,b]}\phi$              & $O_{[0,b]}\phi$                         & $\phi$                               \\          
$H_{[0,b]}\phi$                      & $\phi$                                     & $\phi$                        & $H_{[0,b]}\phi$                                 \\
$H_{[0,b]}\phi$                      & $O_{[0,b]}\phi$                           & $O_{[0,b]}\phi$                         & $H_{[0,b]}\phi$                      \\
 \hline
\end{tabular}

\caption{
Structural rewriting rules $\mathcal{R}$. 
Here \(I=[a,b]\), with \(0\leq a\leq b\), and $\phi$, $\psi$ indicate any $\mathsf{ppSTL}$ formulas. When a new formula $\psi$ (resp., interval $I$) is introduced by a rewriting, it stands for an arbitrary $\mathsf{ppSTL}$ formula (resp., interval).
}
\label{tab:rewritings}
\end{table}

\begin{theorem}[Soundness of the rewriting system]
\label{thm:soundness}
Let $r\in\mathcal{R}$, and $\phi,\phi'\in\ppSTL$ be such that
$\phi'$ is obtained from $\phi$ by applying $r$ to its outermost operator ($\phi\mapsto_r\phi'$).
If $r\in\mathcal{R}^{\uparrow}$, then $\phi\preceq\phi'$.
If $r\in\mathcal{R}^{\downarrow}$, then $\phi'\preceq\phi$.\end{theorem}%
\begin{proof}
See Appendix~\ref{app:soundness}.
\end{proof}

For example, consider the univariate trace
$\sigma=\langle .2,.8,.4\rangle$ over variable $x$ and
the formula $\phi=(x\geq .6)$, whose robustness values
at positions $0,1,2$ are respectively $-.4,.2,-.2$.
Among the applicable rules in Table~\ref{tab:rewritings},
we can choose $\phi\mapsto\ltl{O\phi}$ to generalize it,
obtaining robustness values $-.4,.2,.2$.
Alternatively, we can choose $\phi\mapsto\ltl{H\phi}$
to restrict it, obtaining $-.4,-.4,-.4$.
As guaranteed by Theorem~\ref{thm:soundness},
generalization never decreases robustness at any time point,
whereas restriction never increases it.

\section{Formula learning for early failure detection}
\label{sec:framework}

Here, also based on the 
rewritings $\mathcal{R}$, we define a framework to 
learn interpretable temporal specifications (formulas) for early failure detection over finite discrete-time traces.

Let
$\mathcal{X}$ be a dataset of labelled traces $(\sigma,y)$, where
$y=\top$ denotes a trace ending in failure and $y=\bot$ denotes a good (non-failure) trace.
The objective is to learn a pool $\mathcal{P}$ of temporal specifications able
to detect as early as possible, when used as runtime monitors, whether a partial execution of the system is evolving towards a failure.

Specifically, the framework learns \ppSTL formulas $\phi$ describing temporal patterns that should occur in failure traces and 
\textit{not} occur in good traces. Each learned formula $\phi$ is added to the pool $\mathcal{P}$ as the corresponding safety formula $\mathsf{G}(\neg\phi)$. 
Given a trace $\sigma$, at runtime the pool has access at time $t$ only to the prefix $\sigma_{[0,t]}$. A failure is detected whenever one of the safety formulas is violated on the prefix observed so far.

\paragraph*{GPU-parallel trace checking.}
To evaluate formulas at training time, we use the vectorized,
automata-less \textit{trace-checking} approach
of~\citet{DBLP:conf/ecai/BrunelloGMS25}.
Briefly, given a formula $\phi \in \ppSTL$ and a finite trace $\sigma$,
the procedure computes $\rho(\phi,\sigma,t)$ at every  
time point $0\leq t<|\sigma|$, returning a vector of robustness values of length $|\sigma|$.

Evaluation proceeds bottom-up along the formula's parse tree.
Leaf nodes evaluate atomic predicates, producing robustness
vectors; internal nodes apply Boolean or temporal operators
through vectorized functions that combine these vectors.
Batching traces and simultaneously evaluating multiple formulas
yields a robustness tensor indexed by formula, trace, and time
point, enabling GPU-parallel evaluation.

\subsection{Training of the framework}
\label{sub:training}

\begin{algorithm}[t]
\SetAlgoLined
\DontPrintSemicolon
\fontsize{8}{7}\selectfont
\caption{Framework training phase}
\label{alg:training}
\KwIn{Initial pool $\mathcal{P}$, labelled traces $\mathcal{X}$,
quality requirements $q$, epochs $e_{tot}$, batch size $b$}
\KwOut{Updated pool $\mathcal{P}$}

$\mathcal{X}\gets\textsc{NormalizeTraces}(\mathcal{X})$\;
$\Sigma_\top\gets\{\sigma\mid(\sigma,\top)\in\mathcal{X}\}$ \tcp*{failure traces}
$\Sigma_\bot\gets\{\sigma\mid(\sigma,\bot)\in\mathcal{X}\}$ \tcp*{good traces}
$\widehat{\Sigma}_\bot\gets\Sigma_\bot\cup\textsc{Augment}(\Sigma_\bot)$\;
$F\gets\{(\sigma,\textsc{Augment}(\{\sigma\}))\mid\sigma\in\Sigma_\top\}$\;
$\mathcal{W}\gets\emptyset$ \tcp*{warm-start formulas}
\For{$e=1$ \KwTo $e_{tot}$}{
    $F_e\gets\emptyset$\;
    \For{$(\sigma,A_\sigma)\in F$}{
        $t_\sigma\gets\textsc{EarliestViolation}(\sigma,\mathcal{P})$\;
        \If{$|\sigma_{[0, t_\sigma-1]}| > 0 $}{
            $F_e\gets F_e\cup\{\textsc{Cut}((\sigma,A_\sigma),t_\sigma)\}$\;
        }
    }
    $B\gets\textsc{GenerateBatches}(F_e,b)$\;
    \For{$\beta\in B$}{
        $\Phi\gets\textsc{LearnFormulas}(\beta,\widehat{\Sigma}_\bot,q,\mathcal{W})$\;
        $\mathcal{P}\gets\mathcal{P}\cup\{\mathsf{G}(\neg\phi)\mid\phi\in\Phi\}$\;
        $\mathcal{W}\gets\Phi$\;
    }
    $\mathcal{P}\gets\textsc{CleanPool}(\mathcal{P},\mathcal{X})$\;
}
\Return{$\mathcal{P}$}\;
\end{algorithm}

Training is summarized in Algorithm~\ref{alg:training}, which builds on the progressive extraction scheme of~\citet{DBLP:conf/ecai/BrunelloGMS25}. The
algorithm receives as input an initial pool of formulas $\mathcal{P}$ (possibly empty), a dataset $\mathcal{X}$ of labelled traces, the quality requirements
$q$ that 
extracted formulas must satisfy, the number of epochs
$e_{tot}$, and the batch size $b$. It returns an updated pool $\mathcal{P}$,
enriched with formulas for early failure detection.

First, all traces are normalized to the interval $[0,1]$ using min--max values computed over the entire training set (Line~1). This allows us to clip the formula robustness to $[-1,1]$ by simply ensuring that the constant terms in the formulas also belong to $[0,1]$. 
 The algorithm then separates failure traces from good traces
(Lines~2--3). Good traces are augmented and added to the good traces set $\Sigma_\bot$ (Line~4), while each failure trace $\sigma$ is paired with its own augmented variants $A_\sigma$ (Line~5). 
Augmentation may include
\textit{additive noise}, \textit{smooth drift}, and \textit{time warping}, as defined by the \texttt{tsaug} time-series augmentation library~\cite{wen2020tsaug}.

The set $\mathcal{W}$ is initialized as empty (Line~6). It stores warm-start formulas extracted in the previous call to the  
algorithm \textsc{LearnFormulas}. These formulas are 
used to initialize part of the search population for the next extraction iteration.

The main loop runs for $e_{tot}$ epochs (Lines~7--18). At the beginning of each
epoch, the current pool $\mathcal{P}$ is evaluated on the original failure traces
(Lines~9--12). For each failure trace $\sigma$, the earliest failure detection $t_\sigma$ provided by a formula in the pool is determined through procedure \textsc{EarliestViolation}; then, $\sigma$ and its augmentations $A_\sigma$ are cut to $t_\sigma-1$. If no formula detects a failure on $\sigma$, $t_\sigma = |\sigma|$ and the full traces are retained. If the detection and cut process would lead to an empty trace, then the trace and its augmentations are discarded entirely for the current epoch. This cutting mechanism is what drives
progressive anticipation: once the framework has learned to detect a failure at a certain time, the next epoch is forced to search for formulas explaining an earlier portion of the same failure trajectory.

After cutting, the remaining failure traces are split into batches of size $b$
(Line~13). Each batch $\beta$ is processed independently by \textsc{LearnFormulas} (Line~15), i.e., our novel memetic algorithm that integrates classical evolutionary search with local optimization of numerical constants and robustness-guided formula rewriting. 
The extraction routine receives the batch of failure traces, the augmented set of good traces $\widehat{\Sigma}_\bot$, the quality requirements $q$, and the warm-start set $\mathcal{W}$. It returns a possibly empty set $\Phi$ of formulas, with at most one formula for each failure trace in the batch.

Each extracted formula $\phi\in\Phi$ is inserted into the monitoring pool through its safety counterpart $\mathsf{G}(\neg\phi)$ (Line~16). Thus, as we mentioned, a failure detection corresponds to a violation of a safety formula stored in $\mathcal{P}$. Then, the warm-start set $\mathcal{W}$ is set to the newly extracted formulas (Line~17); the idea is that they can guide the next extraction call, for example, the features occurring in successful formulas can bias the distribution of atomic predicates in the population, transferring information
across batches and epochs.

At the end of each epoch, our newly introduced procedure, \textsc{CleanPool} removes redundant or
non-useful formulas from $\mathcal{P}$ (Line~18). First, formulas with the
same triggering pattern on the training traces are deduplicated by retaining
the one with the largest robustness margin between traces on which the
formula triggers and those on which it does not. Then, a greedy pruning step
removes formulas whose deletion preserves the current coverage of failure
traces while eliminating at least one false alarm on the good traces. When
multiple formulas are eligible, priority is given to the removal producing
the largest reduction in false alarms. Details on the procedure are in
Appendix~\ref{app:clean}.

The final output is the trained pool
$\mathcal{P}$ (Line~19).

\subsection{Memetic formula extraction}
\label{sub:memetic_extraction}

\begin{figure}[t]
    \centering
    \includegraphics[width=.8\linewidth,clip,trim={3.9em 0 0 0}]{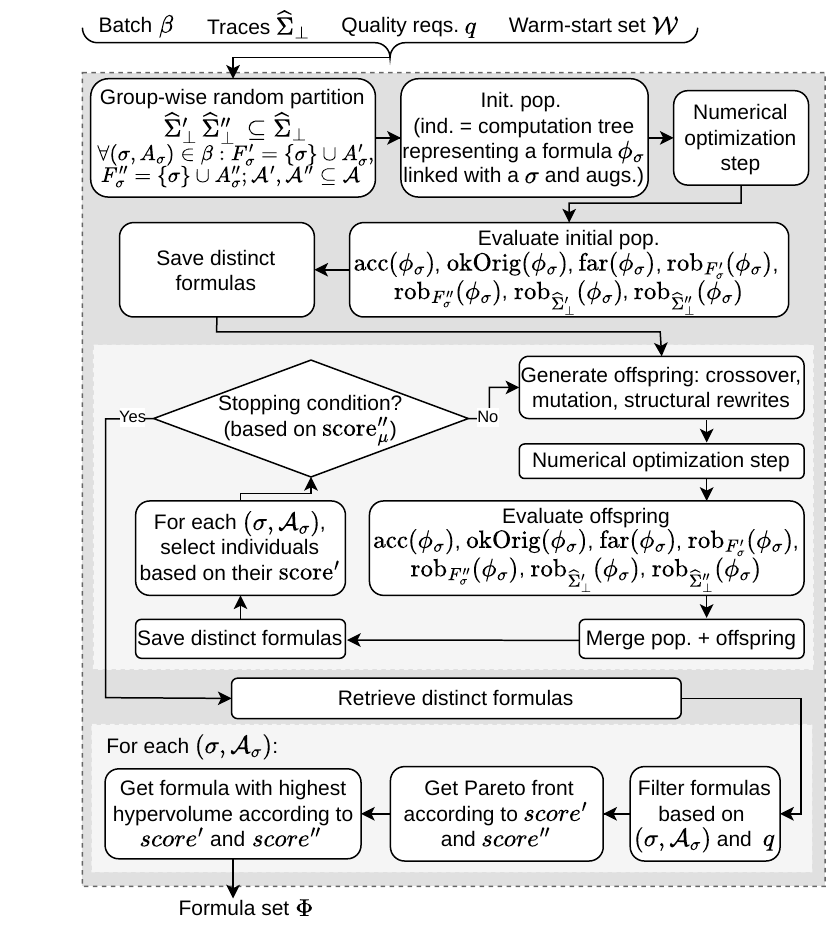}
    \caption{Workflow of the procedure
    $\textsc{LearnFormulas}$.} 
    \label{fig:memetic_extraction}
\end{figure}%

The procedure \textsc{LearnFormulas} implements a \textit{memetic search} over the
space of \ppSTL formulas. Memetic algorithms combine population-based
exploration with problem-specific local search~\cite{NERI20121}. Here,
robustness serves both as fitness and as an indication of whether structural
local search should generalize or restrict a candidate; a second local
component performs derivative-free optimization of thresholds and
temporal bounds. Figure~\ref{fig:memetic_extraction} summarizes the
algorithm; its main components are described next.

\paragraph{Search and early-stopping trace sets.}
The augmented good traces $\widehat{\Sigma}_\bot$ are partitioned into a search
set $\widehat{\Sigma}'_\bot$ and an early-stopping set
$\widehat{\Sigma}''_\bot$. The partitioning is performed group-wise, assigning an
original good trace and all its augmented variants to the same subset, 
preventing information leakage.

For every $(\sigma,A_\sigma)$ in the current batch $\beta$, the failure
augmentations are divided into $A'_\sigma$ and $A''_\sigma$; then, the search and early-stopping sets $F'_\sigma=\{\sigma\}\cup A'_\sigma$, $F''_\sigma=\{\sigma\}\cup A''_\sigma$ are assembled (the original trace $\sigma$ is deliberately retained in both sets to promote specialization to that trace).

\paragraph{Population and initialization.}
Each individual is a computation tree representing a \ppSTL formula $\phi_\sigma$, linked to a failure trace $\sigma$ in the batch---intuitively, the failure behavior for which $\phi_\sigma$ should specialize. Initialization uniformly distributes individuals across failure traces, while guaranteeing that each trace is linked to at least one individual. The initial population contains randomly generated atomic formulas and, when available, the formulas in the warm-start set $\mathcal{W}$, each randomly assigned to one of the current traces. During the evolutionary search, individuals initialized as atomic formulas can grow up to a prescribed maximum computation-tree height (i.e., formula depth; this is a hyperparameter).

\paragraph{Fitness evaluation.}
Candidates are evaluated through the previously mentioned GPU-parallel trace-checking approach. For every $\phi_\sigma$, the evaluation determines its accuracy $\operatorname{acc}(\phi_\sigma)$ on the associated failure trace $\sigma$ and all its augmentations ${A}_\sigma$, whether it correctly handles the original failure trace
$\operatorname{okOrig}(\phi_\sigma)$, and its false-alarm rate
$\operatorname{far}(\phi_\sigma)$ on $\widehat{\Sigma}_\bot$.

The evaluation also computes four class-specific robustness
margins, each in $[-1,1]$ and oriented so that larger values
indicate better behavior. Two margins describe the candidate behaviour
on the search sets, namely
$\operatorname{rob}_{F'_\sigma}(\phi_\sigma)$ and
$\operatorname{rob}_{\widehat{\Sigma}'_\bot}(\phi_\sigma)$; the other two describe it on the  early-stopping
sets, namely
$\operatorname{rob}_{F''_\sigma}(\phi_\sigma)$ and
$\operatorname{rob}_{\widehat{\Sigma}''_\bot}(\phi_\sigma)$. 

Intuitively, good-trace margins $\operatorname{rob}_{\widehat{\Sigma}'_\bot}(\phi_\sigma)$ and $\operatorname{rob}_{\widehat{\Sigma}''_\bot}(\phi_\sigma)$ measure how robustly
$\phi_\sigma$ remains inactive throughout normal operation.
For each good trace $\tau$, we compute
$-\max_{0\leq t<|\tau|}\rho(\phi_\sigma,\tau,t)$:
the maximum measures how close the formula comes to
activating, or how strongly it activates. 
Reversing its sign yields a positive score when the formula
remains robustly inactive throughout the trace, and a
nonpositive score if it activates at any position.
These scores are aggregated separately over
$\widehat{\Sigma}'_\bot$ and $\widehat{\Sigma}''_\bot$ taking the lowest per-trace score in each set,
to obtain
$\operatorname{rob}_{\widehat{\Sigma}'_\bot}(\phi_\sigma)$
and
$\operatorname{rob}_{\widehat{\Sigma}''_\bot}(\phi_\sigma)$,
respectively. 

Instead, failure-trace margins $\operatorname{rob}_{F'_\sigma}(\phi_\sigma)$ and $\operatorname{rob}_{F''_\sigma}(\phi_\sigma)$ reward formulas that
transition robustly from inactivity to activation.
For each failure trace $\tau$, at each time point $0 \leq t < |\tau|$, we consider two
quantities: the negative of the maximum robustness over
all time points preceding $t$, measuring how robustly
$\phi_\sigma$ has remained inactive, and its robustness
at time point $t$, measuring how robustly it activates.
The lower of these two quantities determines the score
at that time point; we retain the highest score across
time points as the per-trace score.
These scores are aggregated separately over
$F'_\sigma$ and $F''_\sigma$,
taking the lowest per-trace score in each set, to obtain
$\operatorname{rob}_{F'_\sigma}(\phi_\sigma)$ and
$\operatorname{rob}_{F''_\sigma}(\phi_\sigma)$,
respectively.

Notably, each margin is estimated through bootstrap resampling and
reported as a conservative one-sided lower confidence bound, thereby
penalizing estimates with high variability.

Ultimately, the search score
$\operatorname{score}'(\phi_\sigma)$ combines the margins $\operatorname{rob}_{F'_\sigma}(\phi_\sigma)$ and $\operatorname{rob}_{\widehat{\Sigma}'_\bot}(\phi_\sigma)$, while the
early-stopping score $\operatorname{score}''(\phi_\sigma)$
combines $\operatorname{rob}_{F''_\sigma}(\phi_\sigma)$ and
$\operatorname{rob}_{\widehat{\Sigma}''_\bot}(\phi_\sigma)$. In both cases, margins $a,b\in[-1,1]$
are normalized to $[0,1]$ as $\bar a=(a+1)/2$ and
$\bar b=(b+1)/2$, and then aggregated as $
\omega\min\{\bar a,\bar b\}
+(1-\omega)\max\{\bar a,\bar b\}$,
where $\omega\in[0.5,1]$ is a hyperparameter. Hence, the
weaker margin receives at least as much weight as the stronger
one. 
Intuitively, a high-scoring formula robustly captures a failure while remaining robustly false on good traces.
The search score guides numerical optimization and evolutionary search, and
its two underlying robustness margins guide structural rewritings. The
early-stopping score does not drive population evolution: it is used for early
stopping and final formula selection.

\paragraph{Archive of distinct formulas.}
After each evaluation step, all newly encountered syntactically distinct formulas
are copied into an archive together with their scores and measures. 
The archive is later used for final formula selection.

\paragraph{Numerical optimization.}
The numerical parameters of each candidate (constants and
temporal bounds) are 
optimized on $\operatorname{score}'$ using SciPy's implementation of gradient-free
\emph{Constrained Optimization BY Linear Approximations} (COBYLA) algorithm~\cite{Powell1994,2020SciPy-NMeth}. 

\paragraph{Evolutionary and structural optimization.}
At every evolutionary loop iteration (generation), the current (parent) population is copied to form an offspring population. According to specified probabilities, each offspring is then modified through crossover, mutation, or a robustness-guided structural rewriting.

Mutation introduces random changes to a candidate (either to operators, variables, or constants), whereas crossover replaces
one of its subtrees with a compatible subtree obtained from another
individual. 
Both operators can modify internal subtrees and provide broad exploration of the formula space.

Structural rewritings are applied only at the formula root, as required by Theorem~\ref{thm:soundness}, and are guided by the search robustness margins
$\operatorname{rob}_{F'_\sigma}(\phi_\sigma)$ and
$\operatorname{rob}_{\widehat{\Sigma}'_\bot}(\phi_\sigma)$. When both margins are negative, formula negation is applied.
Otherwise, a weaker failure margin leads to generalization,
whereas a weaker good-trace margin leads to restriction;
ties favor generalization.
A single compatible rewriting rule is selected at random
from those available in the chosen direction. 
Note that Theorem~\ref{thm:soundness} guarantees that generalization cannot decrease
pointwise robustness, whereas restriction cannot increase it.
The chosen direction aims to improve the weaker margin,
but 
improving one margin may still worsen the other.

As for evolutionary selection, parent and offspring candidates are ranked jointly
according to $\operatorname{score}'$; the highest-ranked candidates are then retained while preserving the number of population slots allocated to each failure trace.

\paragraph{Early stopping.}
At the end of every generation, the algorithm identifies, for each failure
trace, the surviving candidate with the highest search score
$\operatorname{score}'$. The
$\operatorname{score}''$ of these candidates are then averaged ($\operatorname{score}''_\mu$). 
The best observed value of $\operatorname{score}''_\mu$ is tracked across
generations. Search terminates when it fails to improve
over a prescribed patience window, or when the maximum number
of generations is reached (thus guaranteeing termination
of the algorithm).

\paragraph{Final formula selection.}
After termination, 
the archive of distinct formulas encountered is processed independently for every failure trace $\sigma$. 

Candidates that do not satisfy the quality requirements
$q$ are removed: an admissible formula $\phi_\sigma$ must reach a required accuracy $acc_{min} \leq \operatorname{acc}(\phi_\sigma)$, have a false alarm rate at most of a given threshold $\operatorname{far}(\phi_\sigma) \leq far_{max}$, and correctly classify the original failure trace $\operatorname{okOrig} (\phi_\sigma) = \top$.

The Pareto front $\operatorname{PF}_\sigma$ of the remaining candidates is
computed with respect to $\operatorname{score}'$ and
$\operatorname{score}''$. The selected formula is the Pareto-optimal candidate
with the largest single-point hypervolume with respect to the origin: $
    \phi^*_\sigma
    =
    \arg\max_{\phi\in\operatorname{PF}_\sigma}
    \operatorname{score}'(\phi)\operatorname{score}''(\phi)$.
Ties are resolved in favor of the formula with the smallest computation-tree
height. The set $\Phi$ returned by \textsc{LearnFormulas} therefore contains
at most one formula for each failure trace in the batch.

\subsection{Related work}
\label{sec:related}

Our work lies at the intersection of data-driven temporal-logic learning, interpretable time-series classification, and runtime monitoring for early failure detection. Here, we focus on approaches that produce symbolic, interpretable temporal specifications; general black-box failure-prediction methods are outside the scope of the present discussion.

\paragraph{Mining temporal specifications from data.}
Specification mining aims to infer temporal-logic descriptions from observed system behaviours~\cite{bartocci2022survey}.

Early work on parametric temporal logics typically assumes a fixed formula template and searches for numerical predicate thresholds and temporal bounds~\cite{DBLP:conf/rv/AsarinDMN11}; differently from it, our approach also searches for the formula structure. 

TeLEx learns parameters and incrementally constructs formula structures from positive examples only, using a tightness criterion~\cite{DBLP:journals/fmsd/JhaTSSS19}. Unlike this approach, our setting is contrastive: we search for formulas that distinguish failure traces from good behaviour ones.

Other methods jointly learn the structure and numerical parameters of temporal formulas, considering labelled time-series datasets. \citet{DBLP:conf/qest/NenziSBB18} combine evolutionary search over formula structures with a subsequent robustness-based parameter-synthesis phase. Grammar-based genetic programming has likewise been used to mine \STL rules from data~\cite{pigozzi2021mining}. \citet{DBLP:conf/hybrid/MohammadinejadD20} rely on enumerative procedures that systematically explore and prune the space of candidate formulas. Recently, expression optimization has been combined with statistical guarantees on learned temporal predicates~\cite{DBLP:conf/l4dc/SorokaSL25}. 
Decision-tree methods have been proposed to learn STL classifiers from labelled traces~\cite{bombara2016decision}.
Differentiable neural architectures have also been developed to learn \STL classifiers from labelled time series~\cite{DBLP:conf/amcc/LiCVT23}. \citet{DBLP:conf/neus/LiuLARTB25} jointly infers an \STL representation of an expert task and a control policy that satisfies it.  
All these works target specification mining, full-trajectory classification, or control tasks. 
Although time-incremental \STL classifiers can process observed prefixes, they do not provide formal, definitive violation verdicts for runtime-monitorable properties. This capability distinguishes our framework, which learns symbolic safety monitors while optimizing preemptiveness and controlling false-alarm rates, thereby enabling interpretable, formal early failure detection.

\paragraph{Interpretable early failure detection.}
The line of work by~\citet{DBLP:conf/ijcai/BrunelloGMS24,DBLP:conf/ecai/BrunelloGMS25,DBLP:conf/aaai/BrunelloGMS26} learns interpretable temporal formulas for runtime early failure detection, but relies on genetic crossover and mutation operators that are not informed by robustness semantics and therefore cannot exploit such information to guide formula changes. 
Another approach that explicitly uses robustness information to learn \STL detectors of bad behaviours is the framework of~\citet{ipstl}. That framework, however, considers a substantially restricted syntactic fragment of \STL, allowing only formulas made of an outer eventually operator over Boolean combinations of eventually/always predicates, and it uses a robustness-induced partial order to organize the search space as a directed acyclic graph. Our solution is more general: it considers an arbitrary temporal nesting within a substantially richer \ppSTL hypothesis space; and it introduces structural rewriting rules that are provably sound with respect to a robustness preorder,  and uses them to perform semantics-guided local refinement within a memetic algorithm.

\section{Experimental evaluation}
Here we describe the main outcomes of  
our experiments. 
In the Appendix, additional results can be found showing:
\begin{itemize}[leftmargin=*]
    \item the gradual development of preemptive failure detection behaviour during training; see Appendix~\ref{app:extendedres};
    \item the improved interpretability of the extracted formulas; see Appendix~\ref{app:interpr}.
\end{itemize}

\subsection{Workflow of the experiments}

To allow a direct comparison with the previous state of the art, we evaluated our approach on three benchmark datasets: C-MAPSS, Backblaze Hard Drive $S1$, and Tennessee Eastman Process (TEP). Each consists of multivariate time series that either end in a failure event or correspond to normal operation. They are fully described in Appendix~\ref{app:data}.

Our framework relies on 
hyperparameters that guide the training process. 
For each dataset, as detailed in Appendix~\ref{app:hyperpar}, they were tuned on a validation split held out from the training data and the selected configuration was then used to train on the full training set. 
To assess the trade-off between training budget and
performance, we considered two C-MAPSS configurations,
using five and ten epochs, respectively, and tuned them
separately on validation data. 
The resulting formula pool $\mathcal{P}$ was evaluated online on the test set using the \texttt{rtamt} monitor~\cite{nivckovic2020rtamt}. Since the proposed memetic algorithm is stochastic, each experiment was repeated ten times.

The metrics and experimental hardware are detailed in
Appendices D and J.
Specifically, preemptiveness counts the time steps remaining in a failure
trace after the first alarm. An alarm at the final observation
contributes $0$, whereas a missed failure contributes $-1$.
We report the average over all failure traces, including
undetected ones; thus, larger values indicate earlier detection.

\subsection{Results}

\begin{table}[t]
\centering
\resizebox{\linewidth}{!}{%
\begin{threeparttable}
\begin{tabularx}{0.72\textwidth}{p{3.5em}p{9.8em}p{0.6em}p{0.6em}p{1em}p{1em}p{1.6em}p{3.8em}p{3.5em}}
\toprule
\textbf{Dataset} & \textbf{Approach} & \textbf{P} & \textbf{R} & \textbf{FAR} & \multicolumn{3}{c}{\textbf{F1}} & \textbf{Prmt} \cellcolor{gray!7}\\
 & & & & & \textbf{Min} & \textbf{Max} & \textbf{Avg \stdf{std}}\cellcolor{gray!7} & \cellcolor{gray!7}\\
\toprule

\multirow{5}{*}{C-MAPSS}
 & \citet{kim2021multitask} & $.71$ & $\mathbf{1.0}$ & -- & -- & -- & $.83$\cellcolor{gray!7} & -- \cellcolor{gray!7}\\
 & GP-\GppSTL ['24] & $\mathbf{.98}$ & $.64$ & $\mathbf{.01}$ & $.71$ & $.87$ & $.77$\stdf{.05}\cellcolor{gray!7} & -- \cellcolor{gray!7}\\
 & \citet{DBLP:conf/ecai/BrunelloGMS25} & $.92$ & $.86$ & $.05$ & $.85$ & $.92$ & $.89$\stdf{.03}\cellcolor{gray!7} & $24.9\stdf{2.0}$ \cellcolor{gray!7}\\
 & Our (5 epochs) & $.95$ & $.87$ & $.03$ & $\mathbf{.89}$ & $.92$ & $\mathbf{.91}$\stdf{.01}\cellcolor{gray!7} & $21.6\stdf{2.2}$ \cellcolor{gray!7}\\
 & Our (10 epochs) & $.91$ & $.91$ & $.06$ & $.86$ & $\mathbf{.95}$ & $\mathbf{.91}$\stdf{.03}\cellcolor{gray!7} & $\mathbf{28.1}\stdf{2.5}$ \cellcolor{gray!7}\\
\midrule

\multirow{5}{*}{\begin{tabular}[c]{@{}l@{}}Backblaze \\$S1$\end{tabular}}
 & \citet{huang2017hard} & $.51$ & $\mathbf{.54}$ & $.00$ & -- & -- & $.52$\cellcolor{gray!7} & \cellcolor{gray!7}-- \\
 & \citet{lu2020making} & $.87$ & $.41$ & $.00$ & -- & -- & $.55$\cellcolor{gray!7} & \cellcolor{gray!7}-- \\
 & GP-\GppSTL ['24] & $.77$ & $.48$ & $.00$ & $.55$ & $.62$ & $.59$\stdf{.02}\cellcolor{gray!7} & \cellcolor{gray!7}-- \\
 & \citet{DBLP:conf/ecai/BrunelloGMS25} & $.87$ & $.47$ & $.00$ &  $.58$ & $.64$ & $.61$\stdf{.02}\cellcolor{gray!7} & $1.7\stdf{.1}$ \cellcolor{gray!7}\\
 & Our & $\mathbf{.88}$ & $.49$ & .00 & $\mathbf{.59}$ & $\mathbf{.67}$ & $\mathbf{.63}$\stdf{.02} \cellcolor{gray!7} & $\mathbf{1.9\stdf{.3}}$ \cellcolor{gray!7}\\
\midrule

\multirow{5}{*}{TEP}
 & \citet{hajihosseini2018fault} & $1.0$ & $1.0$ & -- & -- & -- & $1.0$\cellcolor{gray!7} & -- \cellcolor{gray!7}\\
 & \citet{onel2019nonlinear} & $1.0$ & $1.0$ & $.00$ & -- & -- & $1.0$\cellcolor{gray!7} & -- \cellcolor{gray!7}\\
 & GP-\GppSTL ['24] & $1.0$ & $1.0$ & $.00$ & $1.0$ & $1.0$ & $1.0$\stdf{.00}\cellcolor{gray!7} & -- \cellcolor{gray!7}\\
 & \citet{DBLP:conf/ecai/BrunelloGMS25} & $1.0$ & $1.0$ & $.00$ & $1.0$ & $1.0$ & $1.0$\stdf{.00}\cellcolor{gray!7} &  196.0\stdf{.0} \cellcolor{gray!7}\\
 & Our & $1.0$ & $1.0$ & $.00$ & $1.0$ & $1.0$ & $1.0$\stdf{.00}\cellcolor{gray!7} & $\mathbf{198.1}\stdf{.0}$ \cellcolor{gray!7}\\
 
\bottomrule

\end{tabularx}
\begin{tablenotes}
\small
\item GP-\GppSTL ['24] = best solution by \citet{DBLP:conf/ijcai/BrunelloGMS24}; \citet{lu2020making} and GP-\GppSTL ['24] results listed as in \citet{DBLP:conf/ecai/BrunelloGMS25}; \citet{DBLP:conf/ecai/BrunelloGMS25} recomputed; others as in the original refs. P = avg. precision; R = avg. recall, Prmt = avg(std) preemptiveness.
\end{tablenotes}
\end{threeparttable}
}
\caption{Main experimental results.\label{tab:table_res}}
\end{table}

\begin{table*}[t]
\centering
\resizebox{1.\textwidth}{!}{%
\begin{threeparttable}
\begin{tabularx}{1.43\textwidth}
{l*{12}{r}}
\toprule
\multirow{2}{*}{\textbf{Ablation case}} &
\multicolumn{4}{c}{\textbf{C-MAPSS (5 epochs)}} &
\multicolumn{4}{c}{\textbf{C-MAPSS (10 epochs)}} &
\multicolumn{4}{c}{\textbf{Backblaze $\bm{S1}$}} \\
\cmidrule(lr){2-5} \cmidrule(lr){6-9} \cmidrule(lr){10-13}
& \textbf{F1} & \textbf{Prmt}
& \textbf{$t_\Delta$%
(\%)} & \textbf{$|\mathcal{P}|$
}
& \textbf{F1} & \textbf{Prmt}
& \textbf{$t_\Delta$%
(\%)} & \textbf{$|\mathcal{P}|$
}
& \textbf{F1} & \textbf{Prmt}
& \textbf{$t_\Delta$%
(\%)} & \textbf{$|\mathcal{P}|$
} \\
\midrule
Complete framework
& $.91$\stdf{.01} & $21.6$\stdf{2.2}
& 0\% & 150.4\stdf{8.9}
& .91\stdf{.03} & $28.1$\stdf{2.5}
& 0\% & 212.7\stdf{11.9}
& .63\stdf{.02} & 1.9\stdf{.3}
& 0\% & 48.7\stdf{4.1} \\
No $\mathcal{R}$
& .70\stdf{.00} & $6.5$\stdf{0.1}
& -60.8\% & 64.0\stdf{2.7}
& .70\stdf{.00} & 6.5\stdf{0.1}
& -73.5\% & 71.1\stdf{4.3}
& .24\stdf{.00} & $-.8\stdf{.0}$
& -62.4\% & 14.0\stdf{1.2} \\
No num. opt.
& $.88$\stdf{.04} & $19.1$\stdf{2.8}
& -84.1\% & 122.4\stdf{10.2}
& .90\stdf{.02} & 24.1\stdf{3.4}
& -86.6\% & 152.0\stdf{12.7}
& .51\stdf{.09} & .7\stdf{1.0}
& -97.0\% & 18.5\stdf{5.6} \\
No $\mathcal{R}$ + no num. opt.
& $.69$\stdf{.02} & $6.2$\stdf{0.4}
& -98.8\% & 44.4\stdf{2.3}
& .70\stdf{.02} & 6.4\stdf{0.4}
& -99.1\% & 51.2\stdf{4.4}
& .35\stdf{.11} & $-.5\stdf{.3}$
& -99.4\% & 8.3\stdf{2.0} \\
No $\mathcal{R}$ + random height init
& .89\stdf{.02} & 20.5\stdf{2.9}
& +90.1\% & 125.8\stdf{3.6}
& .90\stdf{.03} & 24.6\stdf{2.9}
& +271.2\% & 181.5\stdf{8.9}
& .60\stdf{.04} & 1.9\stdf{.4}
& +103.5\% & 35.9\stdf{7.0} \\
Random rewrites
& .91\stdf{.02} & 30.7\stdf{3.1}
& +50.3\% & 188.4\stdf{9.5}
& .89\stdf{.02} & 36.5\stdf{3.6}
& +125.5\% & 257.8\stdf{8.6}
& .61\stdf{.04} & 2.6\stdf{.3}
& +45.6\% & 59.9\stdf{2.7} \\
No CleanPool
& .91\stdf{.03} & 24.2\stdf{3.2}
& +2.8\% & 242.1\stdf{10.5}
& .91\stdf{.02} & 29.3\stdf{3.9}
& -1.3\% & 256.0\stdf{10.5}
& .57\stdf{.09} & 1.7\stdf{.1}
& +0.1\% & 53.4\stdf{4.6} \\
\bottomrule
\end{tabularx}
\begin{tablenotes}
\item
F1 = avg(std) F1 score; Prmt = avg(std) preemptiveness; $t_\Delta$ %
= avg \% change in training time
relative to the complete framework;
$|\mathcal{P}|$ %
= avg(std) number of formulas in the trained pool.
\end{tablenotes}
\end{threeparttable}
}
\caption{Ablation study results, averaged over 10 runs.
\label{tab:ablation}}
\end{table*}

\begin{table}[t]
\centering
\resizebox{.9\linewidth}{!}{%
\begin{threeparttable}
\begin{tabular}{lrrrrr}
\toprule
\textbf{Our approaches} & $\bm{p}$ & $\bm{r}$ & $\bm{r_{\rm rb}}$ & \textbf{Bonf} & \textbf{BH}\\
\midrule
C-MAPSS (5 epochs) & .027  & .43  & .50 & .082 & .041\\
C-MAPSS (10 epochs) & .041   & .39 & .47 & .123 & .041\\
Backblaze $S1$ & .032   & .42 & .50 & .095 & .041\\
\bottomrule
\end{tabular}
\begin{tablenotes}
\small
\item One-sided Mann--Whitney: $p$ = $p$-value; $r$ = effect size $Z/sqrt(n1+n2)$; $r_{\rm rb}$ = rank-biserial correlation. BH = Benjamini--Hochberg adjustment. Bonf = Bonferroni-adjusted values.
\end{tablenotes}
\end{threeparttable}
}
\caption{Statistical comparisons between the F1 scores of our approaches and the reference~\cite{DBLP:conf/ecai/BrunelloGMS25}.\label{tab:significance}}
\end{table}

We compare against the methods evaluated by~\citet{DBLP:conf/ecai/BrunelloGMS25}.
These constitute the most directly comparable baselines under the considered early failure detection setting and were evaluated using the same official training and test splits adopted here. In particular, the framework of~\citet{DBLP:conf/ecai/BrunelloGMS25} is our closest baseline, as it follows a similar formula-extraction and runtime-monitoring setting and achieved the strongest previously reported performance; 
thus, we additionally ran experiments using the authors’ implementation and ten random seeds to assess reproducibility and compare the performance distributions of their approach and ours. Results for the other approaches are taken from the corresponding publications, as reported by~\citet{DBLP:conf/ecai/BrunelloGMS25}.

\paragraph{Improved performance.} The main experimental findings are 
in Table~\ref{tab:table_res}. All values are averages across seeds, unless otherwise stated. %
For C-MAPSS, we present two variants of our framework obtained during hyperparameter tuning, respectively trained for 5 and 10 epochs. 
Both 
achieve the best overall F1 score. The 10-epoch variant also shows 
the highest preemptiveness overall, at the cost of a slightly higher FAR; the two variants thus offer different preemptiveness-FAR trade-offs (earlier precursors might be noisier). 
On Backblaze $S1$, we achieve the best F1 score and preemptiveness.

We compared the distributions of F1 scores across ten runs
of our method and ten runs of the reference
method~\cite{DBLP:conf/ecai/BrunelloGMS25}, using a one-sided
Mann--Whitney U test for independent, unpaired samples. The alternative hypothesis was $H_1: \text{reference} < \text{our method}$. Table~\ref{tab:significance} reports the unadjusted $p$-values, and both standardized and rank-biserial effect sizes. All three comparisons yield unadjusted $p<.05$, with positive effect sizes favoring our method. The results provide evidence that F1 scores from our method tend to be higher than those from the reference method. 
To account for the three comparisons, we report
Bonferroni adjustment for family-wise error control
and Benjamini--Hochberg (BH) adjustment for
false-discovery-rate (FDR) control. 
All comparisons remain significant under BH
at FDR $q=.05$ (adjusted $p=.041$), but not under Bonferroni
at $\alpha=.05$. The evidence for higher F1 scores
survives FDR adjustment, although it does not meet the
stricter family-wise error criterion.

As for TEP, we achieve saturated performance, consistent with previous works. This offers limited insight for comparative analysis; we thus treat the result as a sanity check, 
and do not discuss it further.

\paragraph{Better training efficiency.} We reach such results under a substantially smaller training budget than~\citet{DBLP:conf/ecai/BrunelloGMS25}; we use 100 rather than 500 individuals in the population and fewer epochs: 5 or 10 rather than 15 on C-MAPSS, and 1 rather than 3 on Backblaze~$S1$. On the same machine, this yields average training-time reductions of approximately 40\% for 5-epoch C-MAPSS and 60\% for Backblaze~$S1$, considering measured, end-to-end wall-clock costs.

\paragraph{Online monitoring cost.}
For the sake of completeness, beyond training time, we also assessed the cost of online
monitoring with RTAMT on C-MAPSS training traces,
using single-threaded CPU execution. 
We evaluated synthetic pools of $200$ and $500$ randomly
generated formulas, each of height $10$. The former is
comparable in size to the learned C-MAPSS pools, while the latter tests
scalability to larger pools. The height of 10 exceeds
the maximum of $8$ used during C-MAPSS training
(see Appendix~\ref{app:hyperpar}), thus also testing
deeper formula trees. 
Using RTAMT to update all formulas in the pool at a new incoming
time point, the resulting average complete-pool update latency was $8.48$ ms for $200$ formulas and $21.13$ ms for $500$.

\paragraph{Ablation study.}
Table~\ref{tab:ablation} compares the complete framework with
variants 
disabling robustness-guided formula structure refinement
(No $\mathcal{R}$), disabling numerical optimization (No num. opt.), or disabling both
(No $\mathcal{R}$ + no num. opt.). 
Further variants disable rewrites while initializing the population with  random-height formulas instead of atomic ones (No $\mathcal{R}$ + random height init),
randomly choose rewrites between generalization and restriction
instead of using robustness margins (Random rewrites),
or omit pool cleaning (No CleanPool). 
The results support the complete framework as offering
a favorable overall balance between training time,
F1 score, preemptiveness, and pool size.
A detailed analysis is provided in
Appendix~\ref{app:ablation}.

\section{Conclusions and future work}

We introduced a robustness-guided memetic approach for learning interpretable \STL monitors, improving predictive performance and preemptiveness with less search effort. Future work will consider other logics and data representations, investigate LLM-assisted specification learning, and address the limitations discussed in Appendix~\ref{app:limits}.

\bibliography{biblio}

\clearpage
\appendix

\section{Proof of \cref{thm:soundness}}
\label{app:soundness}

\begin{proof}
We prove the claim by showing that every rewriting in
Table~\ref{tab:rewritings} satisfies the required pointwise robustness
inequality. Since the preorder $\preceq$ is defined pointwise over all
traces and positions, this is sufficient.

Let $\sigma\in(\mathbb{R}^n)^+$ be a non-empty trace,  $0\le i<|\sigma|$ a position, and $\phi$, $\psi$ two \STL formulas. 

\smallskip

\underline{Boolean rewritings.} They follow immediately from the quantitative semantics of \STL. Indeed, given that $\phi\land\psi \equiv \neg(\neg \phi \vee \neg \psi)$,
\[
\rho(\phi\land\psi,\sigma,i)
=
\min\{\rho(\phi,\sigma,i),\rho(\psi,\sigma,i)\}
\le \rho(\phi,\sigma,i),
\]
and similarly for $\psi$. Also, 
\[
\rho(\phi,\sigma,i)
\le
\max\{\rho(\phi,\sigma,i),\rho(\psi,\sigma,i)\}
=
\rho(\phi\lor\psi,\sigma,i),
\]
and again similarly for $\psi$.
Thus adding a disjunct, removing a conjunct, or switching a conjunction with a disjunction are generalizations, while adding a conjunct, removing a disjunct, or switching a disjunction with a conjunction are restrictions.

For implication, note that $\psi\rightarrow\phi\equiv\lnot\psi\lor\phi$,
hence $\rho(\psi\rightarrow\phi,\sigma,i)=\rho(\lnot\psi\lor\phi,\sigma,i)$.
By the disjunction inequality above,
\begin{align*}
\rho(\phi,\sigma,i)\le\rho(\psi\rightarrow\phi,\sigma,i), \\
\rho(\lnot\psi,\sigma,i)\le\rho(\psi\rightarrow\phi,\sigma,i).
\end{align*}
Also, combining the first with $\rho(\psi\land\phi,\sigma,i)\le\rho(\phi,\sigma,i)$
(from the conjunction inequality above) gives
\[
\rho(\psi\land\phi,\sigma,i)\le\rho(\psi\rightarrow\phi,\sigma,i).
\]
Therefore, $\phi\mapsto\psi\rightarrow\phi$ 
and
$\psi\wedge\phi\mapsto\psi\rightarrow\phi$ are generalizations, while
$\psi\rightarrow\phi\mapsto\phi$,
$\psi\rightarrow\phi\mapsto\lnot\psi$, and
$\psi\rightarrow\phi\mapsto\psi\land\phi$ are restrictions.

\smallskip

\underline{Temporal rewritings (unbounded).}
Recall $\ltl{O\phi}\equiv\ltl{\topS\phi}$ and $\ltl{H}\phi\equiv\ltl{\lnot O\lnot\phi}$. Since
$\rho(\top,\sigma,k)=+\infty$ for every $0\le k<|\sigma|$, the semantics of $\ltl{S}$ gives
\begin{align*}
\rho(\ltl{O\phi},\sigma,i)
&=
\max_{j\in[0,i]}\min\{\rho(\phi,\sigma,j),\min_{k\in (j,i]}\rho(\top, \sigma, k)\}\\
&=
\max_{j\in[0,i]}\rho(\phi,\sigma,j).
\end{align*}
Taking $j=i$ in the max yields
\[
\rho(\phi,\sigma,i)\le\rho(\ltl{O\phi},\sigma,i),
\]
i.e., $\phi\mapsto \ltl{O\phi}$ is a generalization, while $\ltl{O\phi}\mapsto \phi$ is a restriction. Applying this to
$\lnot\phi$ and negating $\rho$ gives
\[
\rho(\ltl{H\phi},\sigma,i)=-\rho(\ltl{O\lnot\phi},\sigma,i)\le-\rho(\lnot\phi,\sigma,i)=\rho(\phi,\sigma,i),
\]
i.e., $\ltl{H\phi}\mapsto\phi$ is a generalization and $\phi\mapsto\ltl{H\phi}$ is a restriction. By transitivity of
$\preceq$, $\ltl{H\phi}\preceq\phi\preceq \ltl{O\phi}$, so $\ltl{H\phi}\mapsto \ltl{O\phi}$ is a
generalization and $\ltl{O\phi}\mapsto\ltl{H\phi}$ is a restriction. 

\smallskip

\underline{Temporal rewritings (bounded).} Given an interval $I=[a,b]$, let
$J_I(i) = J_{-}^\sigma(a,b,i) = \{j\mid \max\{0,i-b\}\le j\le i-a\}$, which is empty when $i-a<0$.
Since $\ltl{O_I\phi}\equiv\ltl{\top S_I\phi}$ and
$\rho(\top,\sigma,k)=+\infty$ for every $0\le k<|\sigma|$, we have
$\min_{k\in (j,i]}\rho(\top, \sigma, k)=+\infty$, hence
$\min\{\rho(\phi,\sigma,j),%
\min_{k\in (j,i]}\rho(\top, \sigma, k)\}=\rho(\phi,\sigma,j)$ for
every $j$. Thus
\[
\rho(O_I\phi,\sigma,i)=\max_{j\in J_I(i)}\rho(\phi,\sigma,j),
\]
where, when $J_I(i)=\emptyset$, the right-hand side equals $-\infty$ by
convention.

Also, since $H_I\phi\equiv\lnot O_I\lnot\phi$, we have
\begin{align*}
\rho(H_I\phi,\sigma,i)&=-\rho(O_I\lnot\phi,\sigma,i)\\
&=-\max_{j\in J_I(i)}\rho(\lnot\phi,\sigma,j)\\
&=\min_{j\in J_I(i)}\rho(\phi,\sigma,j),
\end{align*}
where, when $J_I(i)=\emptyset$, the right-hand side equals $+\infty$ by
convention.

For $I=[a=0,b]$, we have $i\in J_I(i)$ for every position $i$, and therefore
$J_I(i)$ is nonempty. Hence
\[
\rho(H_I\phi,\sigma,i)\le \rho(\phi,\sigma,i)\le \rho(O_I\phi,\sigma,i).
\]
Thus, $\ltl{O_{[0,b]}\phi}\mapsto \ltl{H_{[0,b]}\phi}$ is a restriction,
and $\ltl{H_{[0,b]}\phi}\mapsto \ltl{O_{[0,b]}\phi}$ is a generalization.

Since by definition $\ltl{O\phi}\equiv\ltl{O_{[0,\infty)}\phi}$ and
$\ltl{H\phi}\equiv\ltl{H_{[0,\infty)}\phi}$, and for every
$I=[a,b]$ we have
$J_I(i)\subseteq J_{[0,\infty)}(i)=\{0,\ldots,i\}$, it follows that
\begin{align*}
\rho(O_I\phi,\sigma,i)&\le \rho(O\phi,\sigma,i), \\ 
\rho(H\phi,\sigma,i)&\le \rho(H_I\phi,\sigma,i).
\end{align*}
Thus $O_I\phi\mapsto O\phi$ and $H\phi\mapsto H_I\phi$ are
generalizations, while $O\phi\mapsto O_I\phi$ and
$H_I\phi\mapsto H\phi$ are restrictions.

Again for $I=[a=0,b]$, we have $i\in J_I(i)$ for every position $i$. Thus $H_{[0,b]}\phi\mapsto\phi$ and $\phi\mapsto O_{[0,b]}\phi$ are generalizations,
while $O_{[0,b]}\phi\mapsto\phi$ and $\phi\mapsto H_{[0,b]}\phi$ are restrictions.

For the operator since, recall its quantitative semantics:
\begin{align*}
 \rho(\ltl{\phi_1 S_{[a,b]} \phi_2},&\sigma,i) = \\
    \displaystyle\max_{
      j \in J_I(i)
      } &\min\set{\rho(\phi_2,\sigma,j), 
      \min_{k\in (j,i]}\rho(\phi_1,\sigma,k)
      }
\end{align*}
Given that $J_I(i)\subseteq J_{[0,\infty]}(i)$, $\rho(\phi S_I\psi,\sigma,i)
\le
\rho(\phi S\psi,\sigma,i),$
so $\phi S_I\psi\mapsto \phi S\psi$ is a generalization and
$\phi S\psi\mapsto \phi S_I\psi$ is a restriction.
Moreover, for every candidate witness $j\in J_I(i)$,
\[
\min\left\{
\rho(\psi,\sigma,j),
\min_{k\in (j,i]}\rho(\phi, \sigma, k)
\right\}
\le
\rho(\psi,\sigma,j).
\]
Maximizing both sides over the same set $J_I(i)$ yields
\begin{align*}
\max_{j\in J_I(i)} &
\min\left\{
\rho(\psi,\sigma,j),
\min_{k\in (j,i]}\rho(\phi, \sigma, k)
\right\} \\
&\le 
\max_{j\in J_I(i)}
\rho(\psi,\sigma,j).
\end{align*}
By the semantics of $S_I$ and $O_I$, this is exactly
\[
\rho(\ltl{\phi S_I\psi},\sigma,i)
\le
\rho(\ltl{O_I\psi},\sigma,i).
\]
The same argument with $I=[0,\infty)$ gives
\[
\rho(\ltl{\phi S\psi},\sigma,i)
\le
\rho(\ltl{O\psi},\sigma,i).
\]
Thus the rewritings $\phi S_I\psi\mapsto O_I\psi$ and
$\phi S\psi\mapsto O\psi$ are generalizations, and the rewritings
$O_I\psi\mapsto \phi S_I\psi$ and $O\psi\mapsto \phi S\psi$ are
restrictions.

\smallskip

We have now verified, for every 
$r \in \mathcal{R}^{\uparrow}$, that the original formula $\phi$ has robustness no
larger than the rewritten formula $\phi'$ on the trace $\sigma$ at
position $i$. Hence $\phi\preceq\phi'$ for every generalization rewriting.
Likewise, for every $r \in \mathcal{R}^{\downarrow}$, the
rewritten formula $\phi'$ has robustness no larger than the original formula $\phi$ on the trace $\sigma$ at position $i$, hence $\phi'\preceq\phi$ for every restriction rewriting.

Since $\sigma$ and $i$ were arbitrary, the theorem follows.
\end{proof}

\section{Procedure \textsc{CleanPool}}
\label{app:clean}

Let
$
\mathcal{P}
=
\{\mathsf{G}(\neg\phi_1),\ldots,\mathsf{G}(\neg\phi_k)\}
$
be the current pool of $\GppSTL$ safety formulas, and let
$\mathcal{X} = \{(\sigma_n,y_n)\}_{n=1}^{N}$ be the training set, where $y_n=1$
denotes a failure trace and $y_n=0$ a good trace. For each safety formula
$\mathsf{G}(\neg\phi_i)$ and trace $\sigma_n$, we compute the trace-level
robustness
\[
s_{i,n}
=
\min_{0\leq t<|\sigma_n|}
\rho(\neg\phi_i,\sigma_{n,[0,t]},t),
\qquad
a_{i,n}
=
\mathbb{I}[s_{i,n}<0],
\]
where $\mathbb{I}$ denotes the indicator function. Thus, $a_{i,n}=1$
exactly when $\mathsf{G}(\neg\phi_i)$ is violated on $\sigma_n$, thereby
issuing a detection. The vector
$
\bar{a}_i=\langle a_{i,1},\ldots,a_{i,N}\rangle
$
defines the triggering pattern of $\mathsf{G}(\neg\phi_i)$ on the training
set.

Formulas with identical triggering patterns are redundant, since detections
issued by the formulas in the pool are combined disjunctively. For each
formula, we define
\[
m_i
=
\min\left\{
    -\max_{n:a_{i,n}=1}s_{i,n},
    \min_{n:a_{i,n}=0}s_{i,n}
\right\}.
\]
The first term is the smallest absolute robustness among the traces on which
the formula signals a failure, whereas the second is the smallest robustness among
those on which it does not. Hence, $m_i$ is the smallest robustness margin
from the triggering threshold over all training traces. Every formula in the
pool, having been extracted by the procedure $\textsc{LearnFormulas}$, is assumed to trigger on at least one training trace and to remain
inactive on at least one, so both terms are well defined.

Let $i\sim j$ if and only if $\bar{a}_i=\bar{a}_j$. For every
equivalence class $C\subseteq\{1,\ldots,k\}$ induced by $\sim$,
\textsc{CleanPool} retains one formula $\mathsf{G}(\neg\phi_i)$, with
$i\in C$, whose margin $m_i$ is maximal within $C$, and discards all the
other formulas in the class.

\smallskip

The remaining formulas in $\mathcal{P}$ are then pruned greedily. Let
$
c_n
=
\sum_{\mathsf{G}(\neg\phi_i)\in\mathcal{P}} a_{i,n}
$
be the number of formulas triggering on trace $\sigma_n$. For each formula
$\mathsf{G}(\neg\phi_i)\in\mathcal{P}$, we define
\begin{align*}
\Delta_{\mathrm{TP}}(i)
&=
\sum_{n:y_n=1} a_{i,n}\mathbb{I}[c_n=1],
\\
\Delta_{\mathrm{FP}}(i)
&=
\sum_{n:y_n=0} a_{i,n}\mathbb{I}[c_n=1].
\end{align*}
A formula is eligible for removal when
$\Delta_{\mathrm{TP}}(i)=0$ and $\Delta_{\mathrm{FP}}(i)>0$. In that case, its removal preserves the current coverage of failure traces while eliminating
at least one false alarm on the good traces. Among eligible formulas, the
procedure removes the one with the largest $\Delta_{\mathrm{FP}}(i)$. After each removal,
$c_n$, $\Delta_{\mathrm{TP}}(i)$, and $\Delta_{\mathrm{FP}}(i)$ are
recomputed over the updated pool. This greedy step is repeated over the pool until no
eligible formula remains.

As a final remark, \textsc{CleanPool} is designed to preserve failure coverage rather than maximize earliest detection. Nevertheless, the ablation results in Table~\ref{tab:ablation} and Appendix~\ref{app:ablation} show that the procedure does not generally hinder preemptiveness.

\section{Datasets}
\label{app:data}

We rely on three public and well-known benchmark datasets.

The \emph{NASA Commercial Modular Aero-Propulsion System Simulation}
(C-MAPSS) dataset\footnote{\url{https://data.nasa.gov/dataset/C-MAPSS-Aircraft-Engine-Simulator-Data/xaut-bemq}} provides run-to-failure simulations of turbofan jet
engines. We focus on the FD001 subset, which pertains to engines operating under
a single condition (\emph{Sea level}) subject to failures caused by HPC
degradation. Each simulation is a multivariate time series indexed by operational cycle and comprising measurements from 21 engine
sensors, with 100 training traces
(each running until failure) and 100 test traces (each truncated a specified
number of cycles, or "gap," before failure). Following~\cite{kim2021multitask},
we target detection of the \emph{Unhealthy state} class: for training, the
first 70\% of each trace is labeled as normal and the remainder as faulty,
yielding 200 labeled traces; for testing, a trace is labeled good if its
length is below $.7 \times (\text{length} + \text{gap})$ (61 traces), and
faulty otherwise (39 traces).

The \emph{Backblaze Hard Drive} dataset\footnote{\url{https://www.backblaze.com/b2/hard-drive-test-data.html}} consists of ongoing SMART
(Self-Monitoring, Analysis, and Reporting Technology) diagnostic records
collected from hard drives operating in Backblaze data centers. Each trace
reports the date, the drive's serial number, a failure label, and 21
numerical SMART attributes. Following the considered literature, we
restrict our analysis to the ST4000DM000 model and adopt Split~$S1$
from~\cite{DBLP:conf/ecai/BrunelloGMS25}, comprising a training set (October–November
2016; 11423 healthy and 148 failing drives) and a test set (December 2016; 23313 healthy and 86 failing drives). The main challenge of this dataset is the class imbalance between the healthy and failing drives. 

The \emph{Tennessee Eastman Process} (TEP) dataset\footnote{\url{https://doi.org/10.7910/DVN/6C3JR1}} comprises simulated
traces from a fictitious chemical plant, split into 1000 training and 1000
test traces sampled every 3 minutes and labeled as Type~0 (normal) or Type~1
(faulty). Training traces span 25 hours and test traces span 48 hours, with
500 faulty traces in each set. Each trace is described by a trace ID, a fault
type, and 52 process variables capturing the operational state of the
plant's components. Although this dataset has been shown to be easily saturated (see, e.g., \cite{DBLP:conf/ecai/BrunelloGMS25}), we still include it in our experimental evaluation as a sanity check.

\section{Description of the metrics}
\label{app:metrics}
To assess the framework's failure detection performance, we relied on a set of complementary metrics, aligning with previous works: Precision, Recall, F1 score, and False Alarm Rate
(FAR). All of these are computed
from the confusion matrix, in which positive instances correspond to
failures and negative instances to good traces, and which is built from
True Positives (TP), False Positives (FP), True Negatives (TN), and False
Negatives (FN).

Precision and Recall play a central role in classification tasks such as
ours. Precision measures the fraction of predicted failures that are
genuine failures:
\begin{equation*}
    \text{Precision} = \frac{TP}{TP + FP} \; .
\end{equation*}
Recall measures the fraction of actual failures that are correctly
identified, and is especially important in settings where missing a failure
carries a high cost:
\begin{equation*}
    \text{Recall} = \frac{TP}{TP + FN} \; .
\end{equation*}
The F1 score, defined as the harmonic mean of Precision and Recall, is
useful for balancing the need to detect as many failures as possible (high
recall) against the need to avoid mislabeling good traces as failures (high
precision):
\begin{equation*}
    \text{F1 score} = 2 \times \frac{\text{Precision} \times \text{Recall}}{\text{Precision} + \text{Recall}} \; .
\end{equation*}
FAR is critical if false alarms are costly; it measures
the probability that a non-failure is incorrectly flagged as a failure:
\begin{equation*}
    \text{FAR} = \frac{FP}{FP + TN} \; .
\end{equation*}
Finally, let $ \mathcal{P} = \{\mathsf{G}(\neg\phi_1),\ldots,\mathsf{G}(\neg\phi_k)\}$ be a  pool of $\GppSTL$ safety formulas to be monitored. 
Given a full trace $\sigma$, we define the detection time as
\begin{align*}
  t_{\mathcal{P}}(\sigma) = \min\{
  0 \leq t < |\sigma| \; s.t. \; \exists i \in \{1,\ldots,k\} : \\
  \rho(\neg\phi_i, \sigma_{[0,t]}, t) < 0\},
\end{align*}
with $t_{\mathcal{P}}(\sigma)=|\sigma|$ if no such detection time exists. The \textit{preemptiveness} of the prediction is
\[
\operatorname{Prmt}_{\mathcal{P}}(\sigma) = |\sigma| - t_{\mathcal{P}}(\sigma) - 1,
\]
that is, the number of observations remaining in the trace after the first detection; higher values indicate earlier detection. A detection at the last time point of the trace has a preemptiveness of zero, and an undetected failure has $\operatorname{Prmt}_{\mathcal{P}}(\sigma)=-1$.
In determining the average preemptiveness $\operatorname{Prmt}$, undetected failures thus contribute $-1$, as in~\cite{DBLP:conf/ecai/BrunelloGMS25}.

\section{Hyperparameters of the framework}
\label{app:hyperpar}

\begin{table*}[t]
\centering
\resizebox{0.75\linewidth}{!}{%
\begin{tabular}{lp{0.76\linewidth}}
\toprule
\textbf{Name} & \textbf{Description} \\
\midrule

\multicolumn{2}{l}{\textbf{Framework parameters}} \\
\midrule

$seed$
& Random seed used by the framework \\

$e_{tot}$*
& Number of framework epochs, i.e., passes over the training failure traces \\

$b$
& Number of $(\sigma, \mathcal{A}_\sigma)$ pairs processed in each formula-extraction batch \\

$augs\_failure$*
& Number of augmented traces generated from each failure trace \\

$augs\_good$*
& Number of augmented traces generated from each good trace \\

$noise\_kind$*
& Probabilities of applying additive noise, smooth drift, and time warping to an augmented trace \\

$noise\_scale$
& Scale, in $[0,1]$, of the additive Gaussian noise \\

\midrule
\multicolumn{2}{l}{\textbf{Memetic formula-extraction parameters}} \\
\midrule

$popsize$
& Number of individuals in the population of the memetic algorithm \\

$gen_{max}$
& Maximum number of evolutionary iterations performed during each formula-extraction run \\

$patience$
& Early-stopping patience (max iterations without improvement) \\

$es\_{frac}$*
& Fraction of augmented failure traces and good witnesses reserved for evaluating early-stopping \\

$tail\_frac$
& Fraction of the least favorable values aggregated when computing $rob$; (0 = least favorable only) \\

$bootstrap$*
& Number of bootstrap samples used to estimate robustness confidence bounds \\

$lambda\_lcb$*
& Standard-deviation multiplier used to compute bootstrap confidence bounds for the $rob$ scores \\

$far_{max}$*
& Maximum tolerated false-alarm rate on good witness traces for an extracted formula \\

$acc_{min}$*
& Minimum required accuracy on the failure trace and its augmentations for an extracted formula \\

$h_{min/max}$*
& Bound on formula computation tree height, linearly growing from $h_{min}$ to $h_{max}$ along epochs \\

$mutpb$
& Probability of applying mutation over an offspring individual \\

$crosspb$
& Probability of applying crossover over an offspring individual\\

$fitness\_agg\_weight$
& Weight in $[0.5,1]$ assigned to the worse margin when computing $score$\\

$formula\_operators$
& Logical and temporal operators available to the formula search, within \ppSTL \\

\bottomrule
\end{tabular}%
}
\caption{Hyperparameters of the framework (top) and the memetic formula-extraction algorithm (bottom). An asterisk (*) denotes the hyperparameters that are, empirically, more susceptible to tuning. Others can be left at a default value (see Table~\ref{tab:tuning}).}
\label{tab:hyperpar}
\end{table*}

As described in the main paper, we carried out a tuning phase for each
dataset. To this end, each training set was randomly split into a 90\%
training and a 10\% validation subset, using a stratified split on the
failure label; traces were grouped so as to avoid
fragmenting them across the two partitions.

For the hyperparameters shared with~\cite{DBLP:conf/ecai/BrunelloGMS25}, we
started from their recommended settings and focused on ranges close to their
identified optima. 
Since an exhaustive grid search over all parameter combinations was
computationally infeasible, we relied on the \texttt{Hyperopt-sklearn}
library\footnote{\url{https://github.com/hyperopt/hyperopt-sklearn}} with a
budget of 30 iterations. Each parameter combination was scored by the average
F1 over three independent framework executions, with the goal of maximizing
F1. 
Although several hyperparameters were considered, many were kept fixed at
pre-determined, sensible values; we do not exclude that a more comprehensive
search could yield even better results for these. Others, instead,
consistently converged to the same value across all datasets, and can
thus be regarded as sensible default choices.

Table~\ref{tab:hyperpar} summarizes the framework's hyperparameters, together with a brief description of each and an indication of which ones are the most likely to affect performance if tuned, based on our empirical trials. Table~\ref{tab:tuning} reports the hyperparameter tuning ranges and final values for every dataset.

\begin{table}[t]
\centering
\resizebox{\linewidth}{!}{%
\begin{threeparttable}
\begin{tabular}{lrrrrr}
\toprule
\multirow{2}{*}{\textbf{Name}} &
\multirow{2}{*}{\textbf{Search values}} &
\multicolumn{2}{c}{\textbf{C-MAPSS}} &
\multirow{2}{*}{\textbf{Backblaze} $\boldsymbol{S1}$} &
\multirow{2}{*}{\textbf{TEP}} \\
\cmidrule(lr){3-4}
& & \textbf{5 epochs} & \textbf{10 epochs} & & \\
\toprule

$e_{tot}$ & $\{1, 2, 5, 10, 15\}$ & $5$ & $10$ & 1 & 2 \\

$b$ & $\{5, 10, 20\}$ & $5$ & $5$ & $5$ & $20$ \\

$augs\_failure$ & $\{0, 2, 5, 10\}$ & $10$ & $10$ & 5 & 2 \\

$augs\_good$ & $\{0, 2, 10, 30, 50\}$ & $30$ & $30$ & 0 & 2 \\

$noise\_kind$ & $[0,1],[0,1],[0,1]$ & $.3,.3,.3$ & $.3,.3,.3$ & $1.0,.0,.0$ & $.3,.0,.0$ \\

$noise\_scale$ & .01 & $.01$ & $.01$ & .01 & $.01$ \\

\midrule

$popsize$ & $100$ & $100$ & $100$ & $100$ & $100$ \\

$gen_{max}$ & $200$ & $200$ & $200$ & $200$ & $200$ \\

$patience$ & $\{20, 50, 75, 100\}$ & $75$ & $75$ & 20 & $75$ \\

$es\_{frac}$ & $\{0.1, 0.33, 0.5, 0.75\}$  & $.75$ & $.75$ & 0.5 & $.33$\\

$tail\_frac$ & $0$ & $0$ & $0$ & $0$ & $0$ \\

$bootstrap$ & $\{20, 40\}$ & $20$ & $20$ & 40 & $20$ \\

$lambda\_lcb$ & $\{1.96, 2.576\}$ & $2.576$ & $1.96$ & 2.576 & $1.96$ \\

$far_{max}$ & $\dagger$ & $.003$ & $.003$ & 0.00005 & $.0$ \\

$acc_{min}$ & $\{0.75, 1\}$ & $.75$ & $.75$ & 1 & $.75$ \\

$h_{min/max}$ & $\{1,2,4\}, \{2,4,8\} $ & $1,8$ & $2,8$ & $4,4$ & $1,4$ \\

$mutpb$ & $.05$ & $.05$ & $.05$ & $.05$ & $.05$ \\

$crosspb$ & $.1$ & $.1$ & $.1$ & $.1$ & $.1$ \\

$fitness\_agg\_weight$ & $.9$ & $.9$ & $.9$ & $.9$ & $.9$ \\

$formula\_operators$ & all & all & all & all & all \\

\bottomrule
\end{tabular}%
\begin{tablenotes}
\footnotesize
\item[$\dagger$] 
For each dataset, $far_{max}$ was chosen among the fractional values leading to at most 0, 1, or 10 false positives.
\end{tablenotes}
\end{threeparttable}
}
\caption{Hyperparameter tuning ranges and selected values.\label{tab:tuning}}
\end{table}

\section{Extended results}
\label{app:extendedres}

For the two cases of C-MAPSS (10 epochs) and Backblaze $S1$ we report the evolution, as training steps progress, of the number of formulas included in the monitoring pool $\mathcal{P}$, the pool's F1 score, and its preemptiveness on the test set.

\begin{figure}[h]
    \centering

    \begin{subfigure}{0.75\columnwidth}
        \centering
        \includegraphics[width=\linewidth]{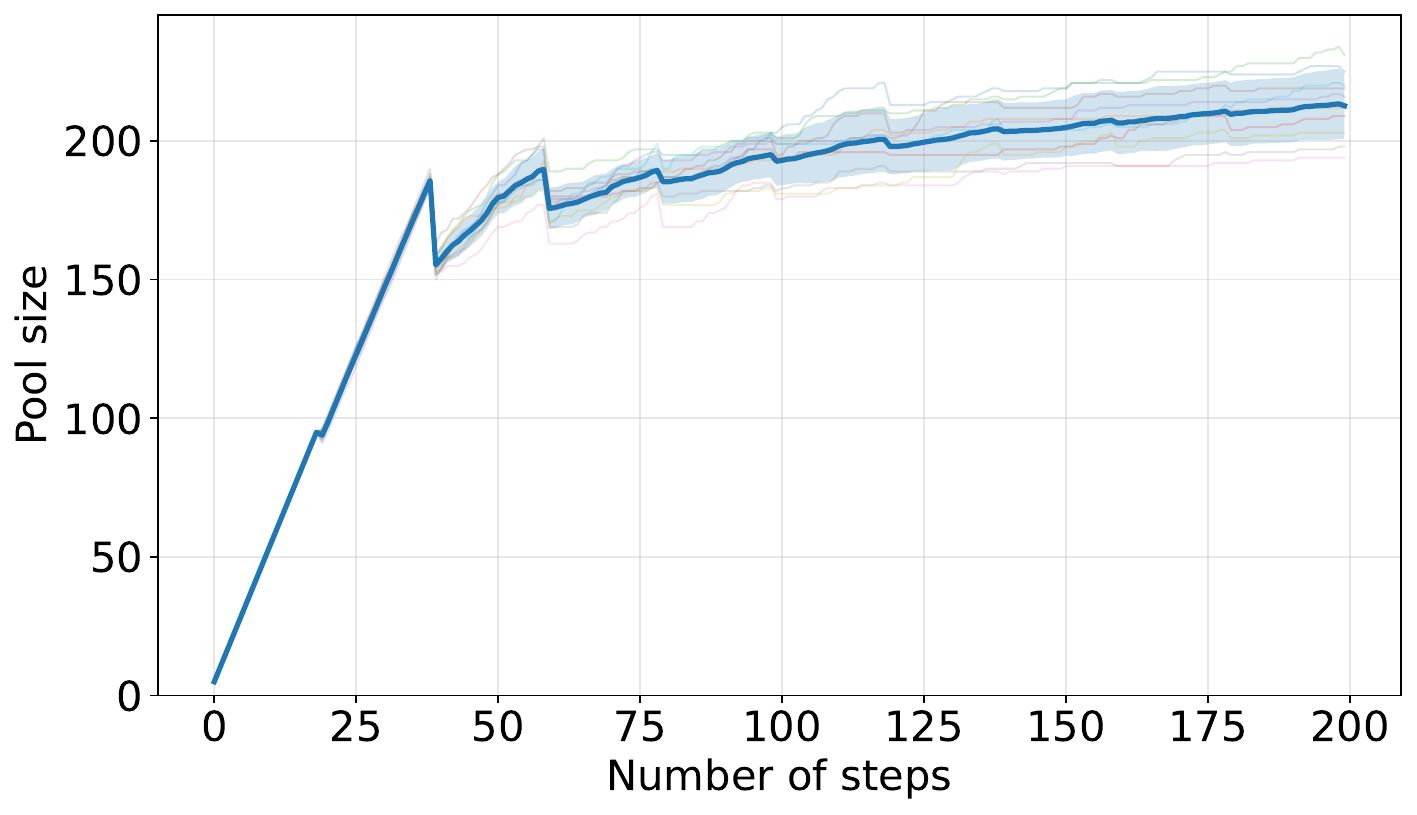}
        \caption{Number of formulas in the pool $\mathcal{P}$.}
        \label{fig:pool_cmapss_10}
    \end{subfigure}

    \begin{subfigure}{0.75\columnwidth}
        \centering
        \includegraphics[width=\linewidth]{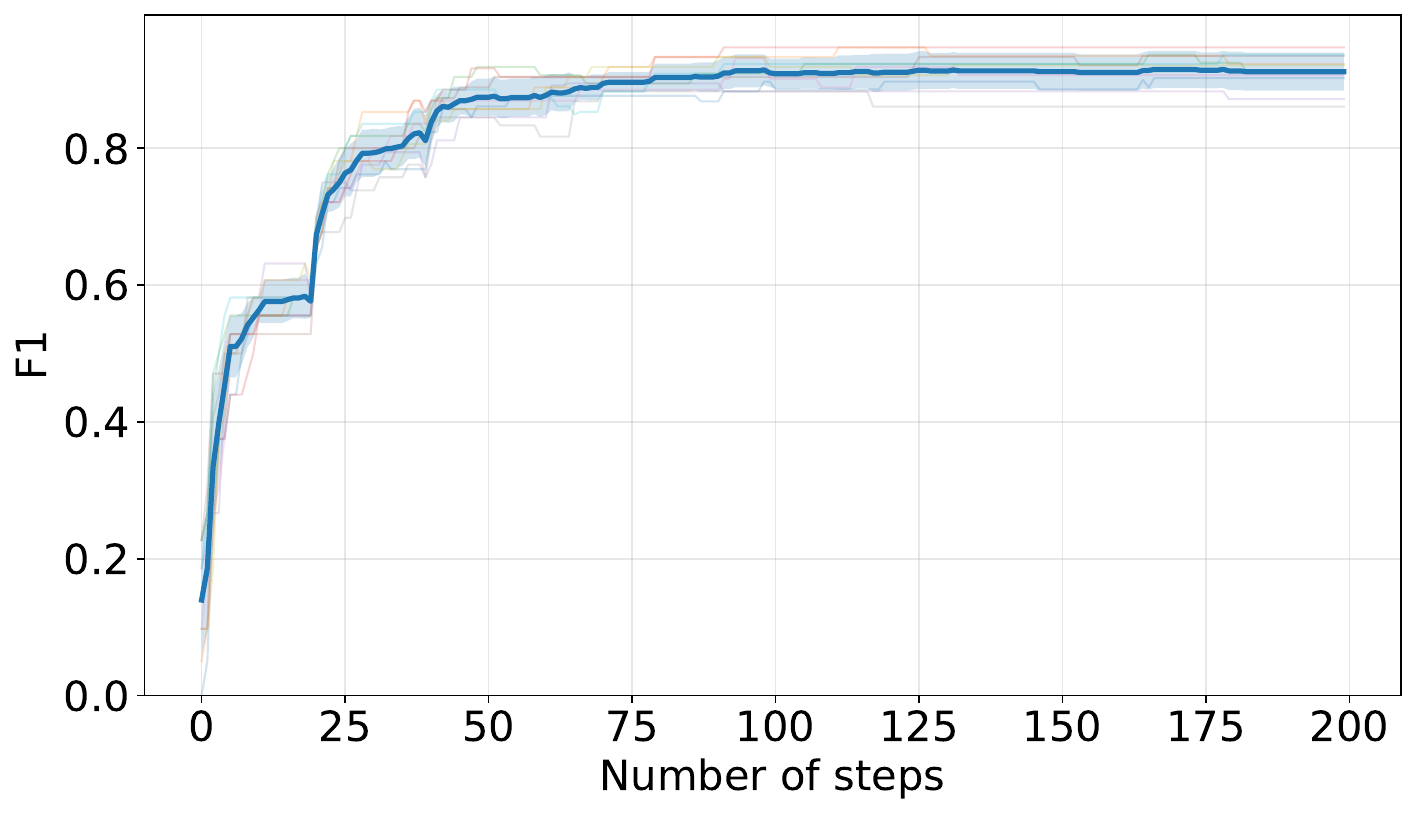}
        \caption{F1 score over test set instances.}
        \label{fig:f1_cmapss_10}
    \end{subfigure}

    \begin{subfigure}{0.75\columnwidth}
        \centering
        \includegraphics[width=\linewidth]{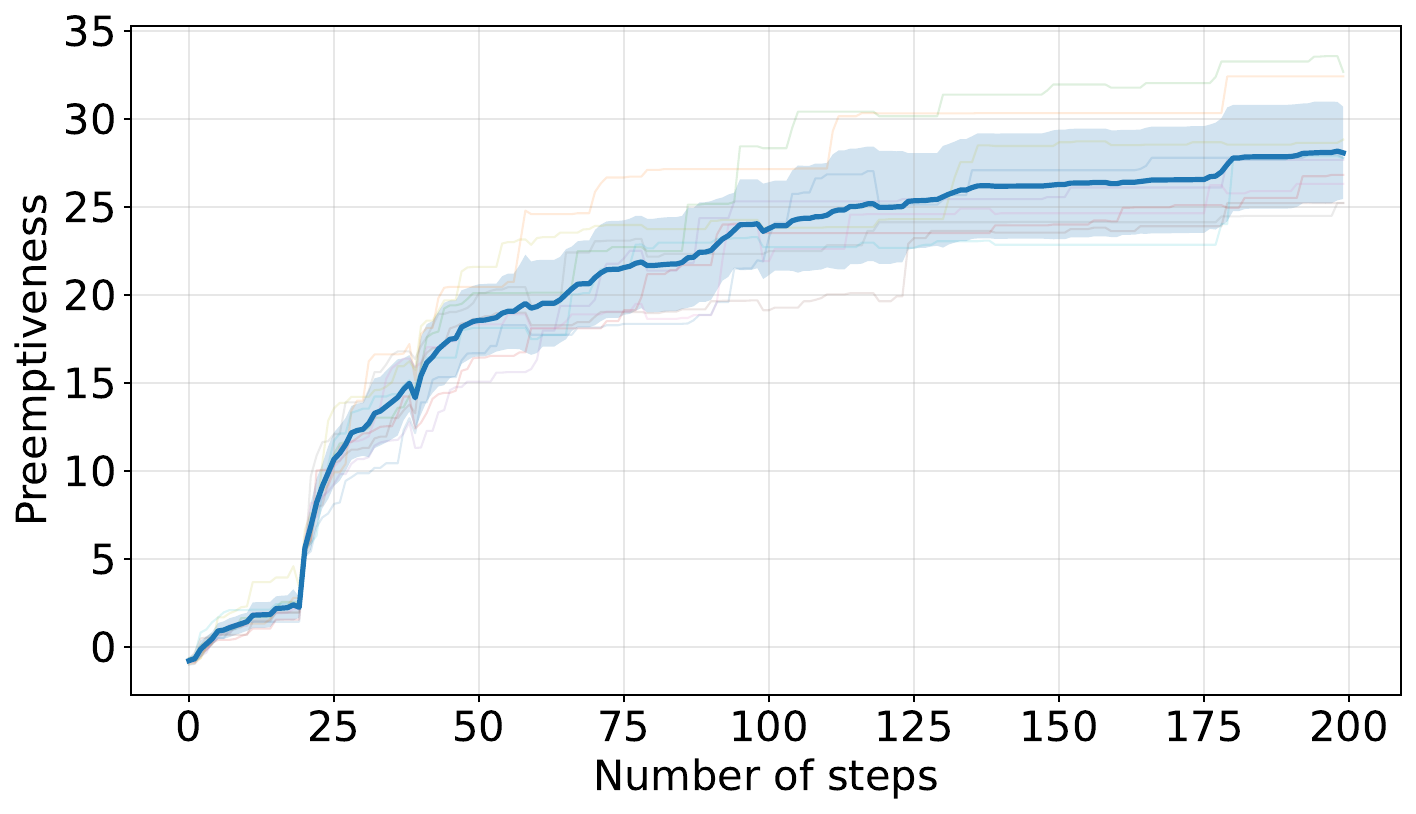}
        \caption{Preemptiveness over test set instances.}
        \label{fig:preempt_cmapss_10}
    \end{subfigure}

    \caption{Statistics of the framework along the training steps (C-MAPSS, 10 epochs). Transparent curves: single runs. Blue curve: average value. Shaded area: standard deviation.}
    \label{fig:ext_cmapss_10}
\end{figure}

Figure~\ref{fig:ext_cmapss_10} focuses on C-MAPSS. As the
training iterations go on, the number of formulas in the
monitoring pool $\mathcal{P}$ increases with a logarithmic pattern
(Figure~\ref{fig:pool_cmapss_10}): at the beginning many
formulas are added, and then the size of the pool stabilizes, as no
additional preemptive failure patterns can be discovered. The saw-tooth pattern of
the curve is due to formulas being removed from the pool at the
end of each epoch by the procedure \textsc{CleanPool} of
Algorithm~\ref{alg:training}. New formulas bring a clear contribution
to the F1 score (Figure~\ref{fig:f1_cmapss_10}), which is also not
hindered by the removal of formulas performed by \textsc{CleanPool}. A
similar reasoning also applies to the evolution of preemptiveness
(Figure~\ref{fig:preempt_cmapss_10}), which confirms once again the
iterative anticipatory behaviour of the framework.

\begin{figure}[h]
    \centering

    \begin{subfigure}{0.75\columnwidth}
        \centering
        \includegraphics[width=\linewidth]{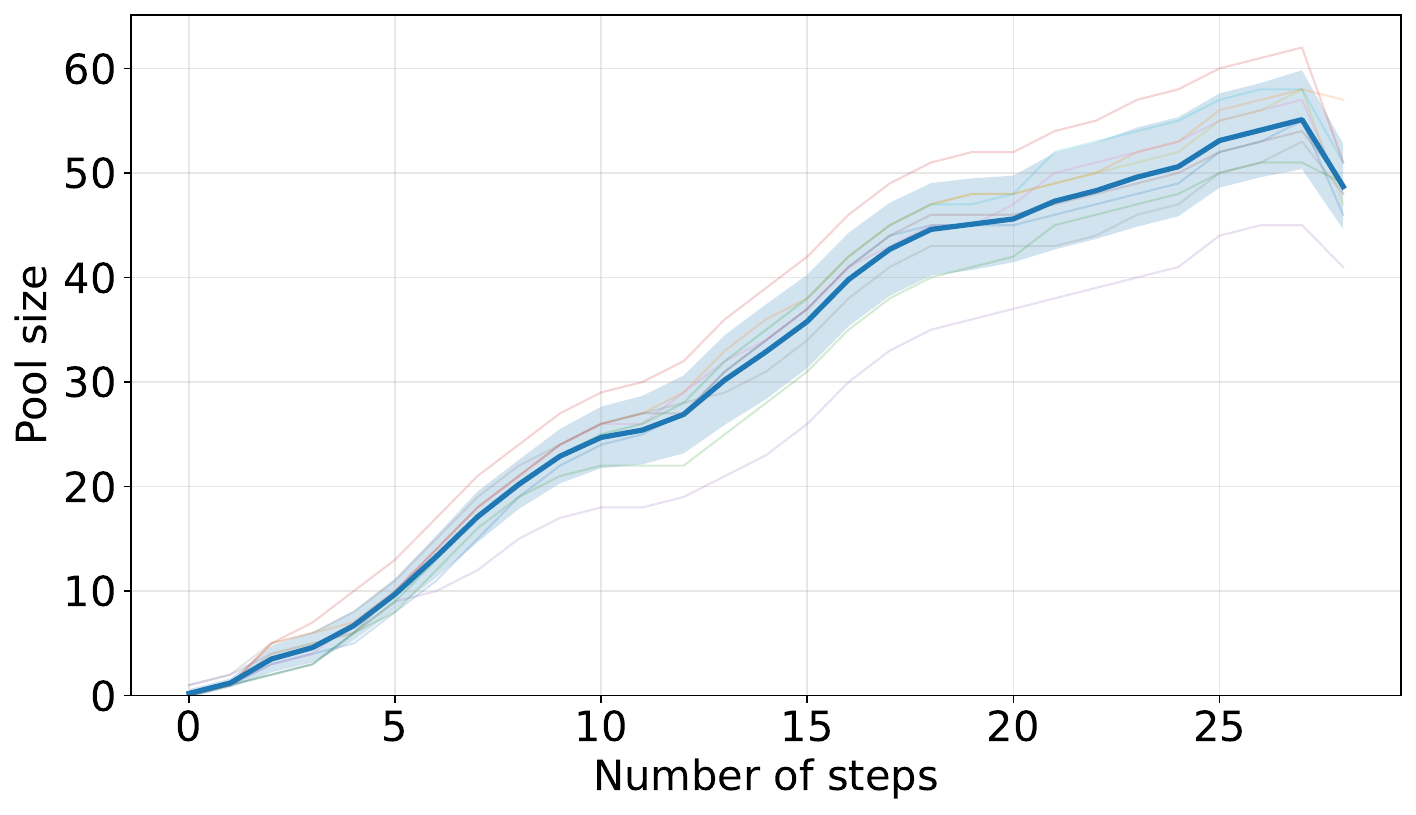}
        \caption{Number of formulas in the pool $\mathcal{P}$.}
        \label{fig:pool_smart_10}
    \end{subfigure}

    \begin{subfigure}{0.75\columnwidth}
        \centering
        \includegraphics[width=\linewidth]{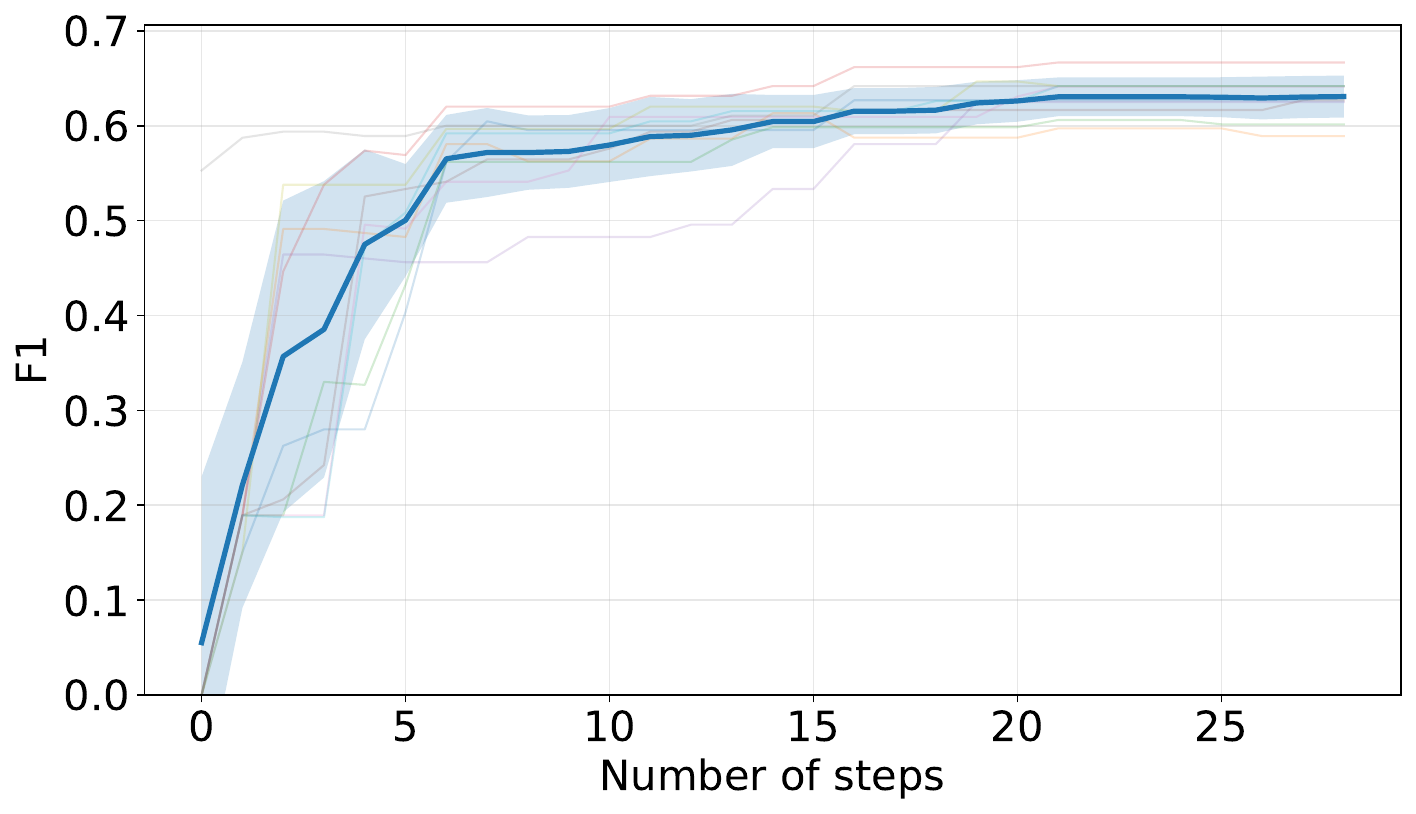}
        \caption{F1 score over test set instances.}
        \label{fig:f1_smart_10}
    \end{subfigure}

    \begin{subfigure}{0.75\columnwidth}
        \centering
        \includegraphics[width=\linewidth]{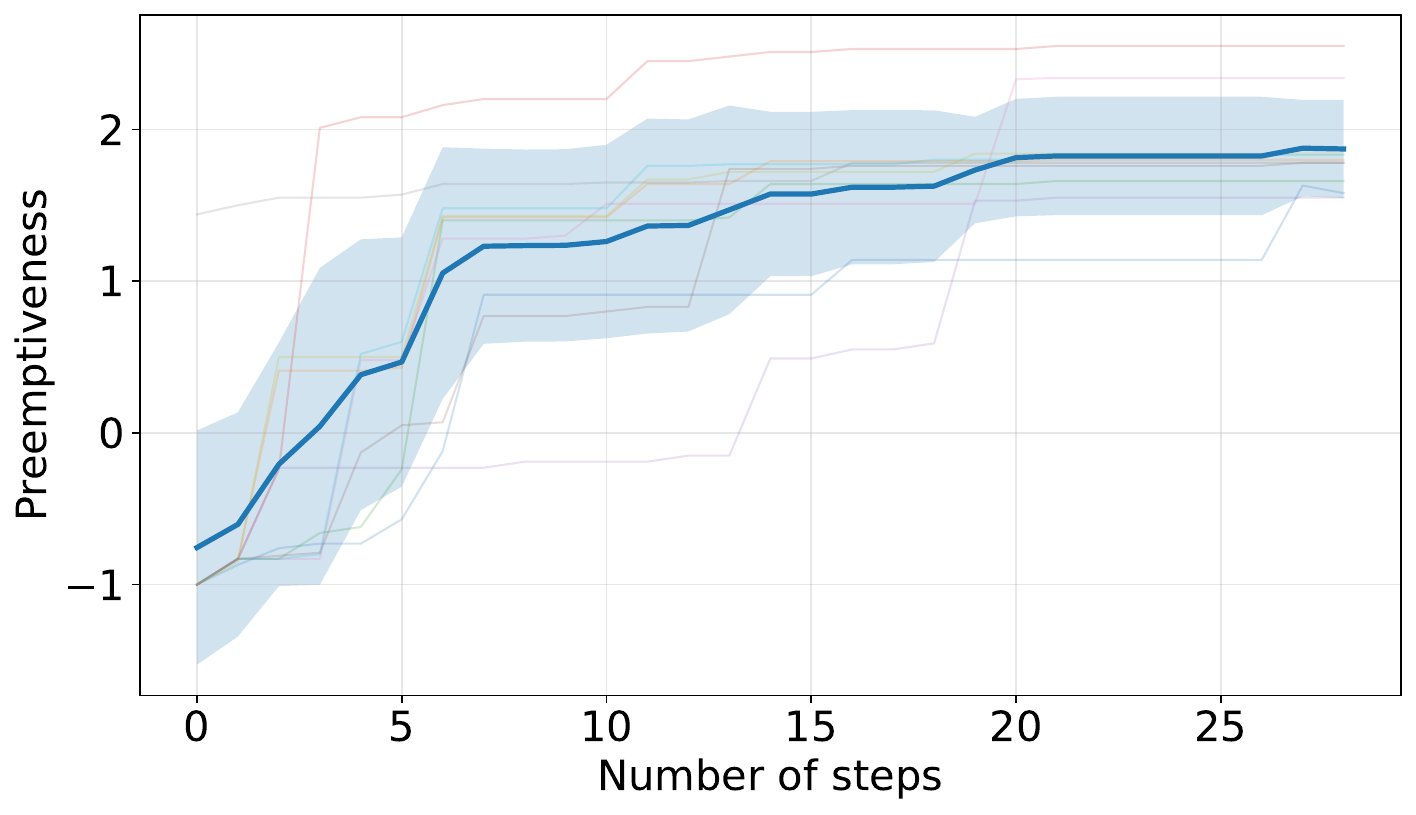}
        \caption{Preemptiveness over test set instances.}
        \label{fig:preempt_smart_10}
    \end{subfigure}

    \caption{Statistics of the framework along the training steps (Backblaze $S1$). Transparent curves: single runs. Blue curve: average value. Shaded area: standard deviation.}
    \label{fig:ext_smart}
\end{figure}

Figure~\ref{fig:ext_smart} shows similar results for Backblaze $S1$.
Here, the main difference is that the logarithmic growth pattern in
pool size is less pronounced, given the single training
epoch used; F1 and preemptiveness nonetheless follow the same overall increasing trend observed for C-MAPSS.

\paragraph{Reusing FD001 hyperparameters on FD003.}
To assess whether the hyperparameters identified on C-MAPSS FD001 generalize to a related but slightly more complex scenario, we trained and evaluated the framework on C-MAPSS FD003 using the five-epoch FD001 hyperparameter configuration, without any FD003-specific tuning. FD001 and FD003 belong to the same domain and share a single operating condition; however, FD003 contains two fault modes---HPC degradation and fan degradation---whereas FD001 contains only HPC degradation. Across ten runs, average precision, recall, and FAR were $.88$, $.89$, and $.10$, respectively; average F1 and \textsc{Prmt} were $.88$ (std $.02$) and $45.7$ (std $5.1$), respectively. The obtained average preemptiveness indicates that the reused FD001 hyperparameter configuration supports anticipatory detection also on FD003. 
The resulting F1 is $.03$ points below the $.91$ we obtained on FD001, and $.05$ below the result of $.93$ obtained by \citet{kim2021multitask} on FD003; given the additional failure heterogeneity, this provides preliminary evidence that the configuration is not narrowly specific to the single failure mechanism considered in FD001 and suggests the potential to amortize tuning costs across related subsets.

\section{Ablation study}
\label{app:ablation}

Disabling rewrites (Table~\ref{tab:ablation}, No $\mathcal{R}$) while retaining the
framework's atomic formula initialization of the memetic algorithm population greatly reduces training
time, but substantially lowers F1 and preemptiveness.
These results differ from those reported by
\citet{DBLP:conf/ecai/BrunelloGMS25}, whose approach uses
random-height initialization. This distinction matters:
without rewrites, structural variation relies on crossover
and mutation, which have limited opportunities to develop
useful structures from atomic individuals.
Consistently, for example, the final C-MAPSS 10-epoch pools contain
$162.2$ distinct threshold-free formula patterns on average, compared with $10.5$ without rewrites; average formula lengths are respectively
$104.5$ and $31.9$ characters.

Removing numerical optimization alone (Table~\ref{tab:ablation}, No num. opt.) also
reduces training time and weakens detection performance,
although generally less markedly than removing rewrites.

Disabling both previous components (Table~\ref{tab:ablation}, No $\mathcal{R}$ + no num. opt.)
likewise yields substantially weaker performance than the
complete framework, although their effects are not exactly additive.

Replacing atomic initialization with random-height formulas
while keeping rewrites disabled
(Table~\ref{tab:ablation}, No $\mathcal{R}$ + random height init) recovers much of
the lost performance, but substantially increases training
time. This supports guided formula rewrites as an efficient strategy
to develop useful structures incrementally from simple
initial formulas.

Choosing rewrite directions randomly instead of using
robustness margins (Table~\ref{tab:ablation}, Random rewrites) achieves earlier
detection and produces larger pools. But, it also typically lowers F1 and increases training time. Thus, structural
variety alone is insufficient: margin guidance helps balance
detection quality, preemptiveness, and search cost.

CleanPool primarily improves pool compactness. Removing it (Table~\ref{tab:ablation}, No CleanPool)
enlarges for example C-MAPSS-10 pools by $20.4\%$, with nearly unchanged
F1 and a modest preemptiveness gain. Its training overhead is negligible.

Finally, note how in Table~\ref{tab:ablation} average preemptiveness (\textsc{Prmt}) can be negative
because undetected failure traces contribute a value of $-1$.

\section{Interpretability}
\label{app:interpr}

We first report brief statistics on the number and length of the formulas extracted by our method, comparing them with those reported by~\citet{DBLP:conf/ecai/BrunelloGMS25}. We then present notable examples of interpretable formulas we extracted.

\subsection{Statistics over the learned formulas}
Table~\ref{tab:formula-interp} reports the average pool size and the average formula length, measured as the total number of characters, including whitespace, for our approach and the method proposed by~\citet{DBLP:conf/ecai/BrunelloGMS25} on the C-MAPSS and Backblaze $S1$ datasets. Across both C-MAPSS configurations, our approach produces smaller formula pools and substantially shorter formulas. The same trend is observed on Backblaze $S1$, where our method again yields both a smaller average pool size and a lower average formula length.

These results can be attributed to two characteristics of our framework. First, the reduced number of training epochs contributes to limiting the size of the pool $\mathcal{P}$, an effect further reinforced by the $\textsc{CleanPool}$ procedure, as shown in Appendix~\ref{app:extendedres}. Second, the use of rewriting rules contributes to limiting formula complexity by exploring the search space of \ppSTL formulas from atomic formulas and extending them only when necessary.

\begin{table}[t]
\centering
\resizebox{\linewidth}{!}{%
\begin{tabular}{llrr}
\toprule
\textbf{Dataset} &
\textbf{Method} &
\textbf{Average pool length} &
\textbf{Average formula length} \\
\midrule
\multirow{3}{*}{C-MAPSS}
& \citet{DBLP:conf/ecai/BrunelloGMS25} & 288.00 & 261.06 \\
& Ours (5 epochs)  & 150.40 & 96.65  \\
& Ours (10 epochs) & 212.70 & 104.24 \\
\midrule
\multirow{2}{*}{Backblaze $S1$}
& \citet{DBLP:conf/ecai/BrunelloGMS25} & 51.20 & 224.00 \\
& Ours & 48.70 & 123.39 \\
\bottomrule
\end{tabular}
}
\caption{Average pool and formula lengths for our method and the reference method proposed by~\citet{DBLP:conf/ecai/BrunelloGMS25}.}
\label{tab:formula-interp}
\end{table}

\subsection{Interpretable formulas}
We now provide three examples of interpretable formulas extracted by the framework, one for each dataset.

\paragraph{C-MAPSS.}
During a training run of the framework, at a certain iteration, formula
$\phi$ was extracted:
\begin{align*}
\phi
=
\neg
\left(
    \mathrm{sensor}_7 \geq 551.148511
\right).
\end{align*}
By the standard C-MAPSS interpretation, \(\mathrm{sensor}_7\) represents
the total pressure at the outlet of the high-pressure compressor, 
denoted by \(P_{30}\). The formula signals a failure when it evaluates to
$\top$; or, equivalently, when its safety counterpart $\ltl{G}(\neg \phi) \in \mathcal{P}$ evaluates to $\bot$.
At a later iteration, the violation of $\ltl{G}(\neg \phi)$ led to the
extraction of formula $\psi$:
\begin{align*}
\psi
=
\ltl{Y}
\left(
    \mathrm{sensor}_8 \geq 2388.24345
\right)
\land \\
\neg
\left(
    \mathrm{sensor}_7 \geq 552.61095
\right).
\end{align*}
Here, \(\mathrm{sensor}_8\) represents the physical fan speed, denoted by
\(N_f\). Formula $\psi$ was added to the pool as
$\ltl{G}(\neg \psi)$.

\begin{figure}[t]
    \centering
    \includegraphics[width=\linewidth]{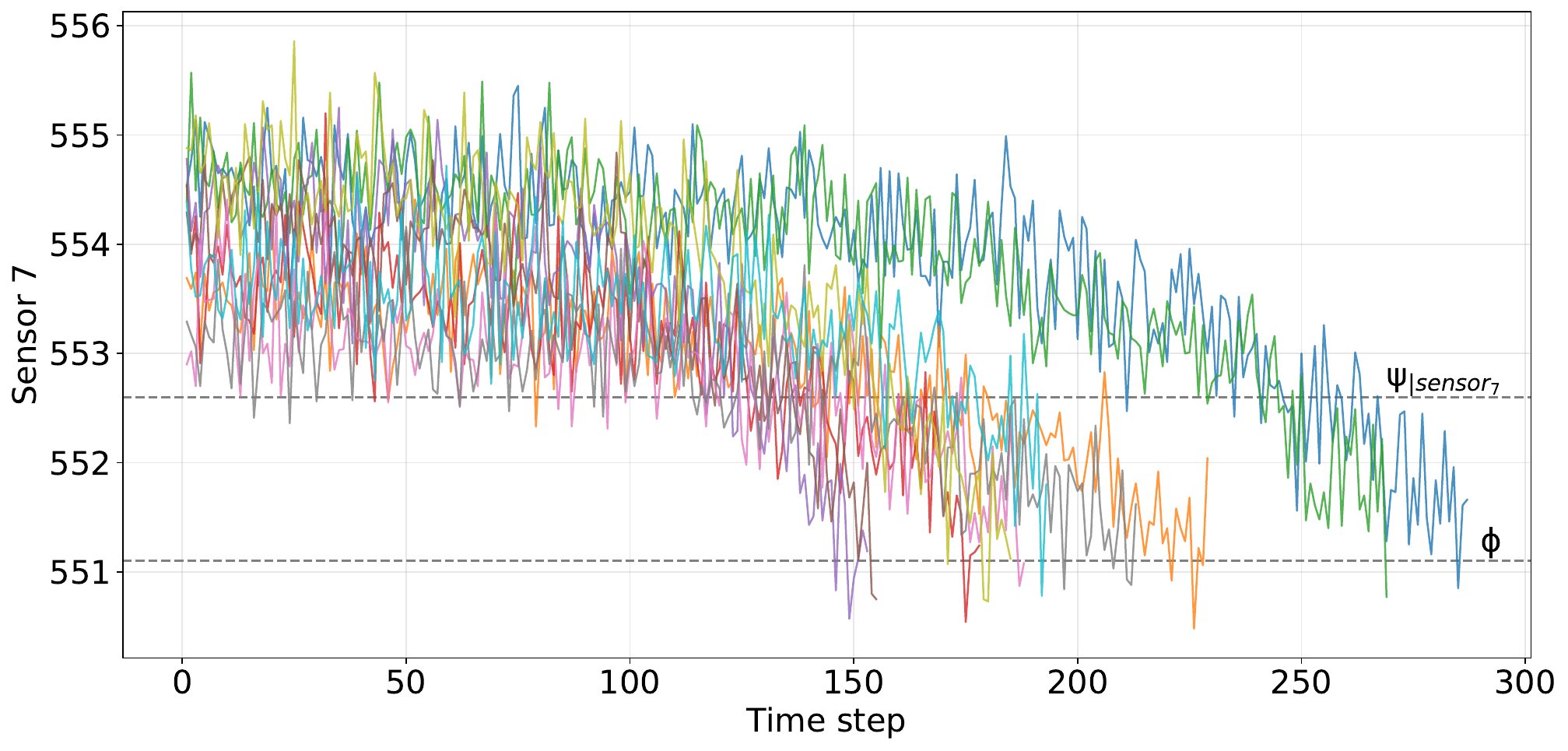}
    \caption{A sample of C-MAPSS run-to-failure traces showing the decreasing trend of $\mathrm{sensor}_7$. Dashed lines indicate the thresholds used in $\phi$ and $\psi$.}
    \label{fig:cmapss_7}
\end{figure}

Given the behaviour of Algorithm~\ref{alg:training},
at runtime formula $\ltl{G}(\neg \psi)$ is expected to be violated before
formula $\ltl{G}(\neg \phi)$. Thus, overall, the two formulas capture a
decreasing trend in the value of \(\mathrm{sensor}_7\) that leads to failure, which is indeed
observed in several run-to-failure instances of the dataset.
Figure~\ref{fig:cmapss_7} shows ten such instances, randomly sampled from
the training split, exhibiting exactly that behaviour.

\paragraph{Backblaze $\boldsymbol{S1}$.} 
An interesting formula extracted from the hard-drive dataset is
\begin{align*}
\phi
=
\left(
\mathrm{SMART}_{197} \geq 26.6
\right)
\land 
\left(
\mathrm{SMART}_{240} \geq 20295.1
\right),
\end{align*}
subsequently added to the monitoring pool $\mathcal{P}$ as
$\ltl{G}(\neg\phi)$. 
The value of $\mathrm{SMART}_{197}$ represents the
current pending-sector count, namely the number of disk sectors that could
not be read reliably and are waiting to be retested or remapped; according to the SMART documentation, this is a critical attribute that might predict a drive failure.\footnote{\url{https://www.seagate.com/www-content/support-content/samsung/internal-products/spinpoint-m-series/en-us/docs/100772113c.pdf}} The value of $\mathrm{SMART}_{240}$ is associated with the cumulative number of head-flying hours and
can provide an indication of the operational exposure of the drive. 
Thus, overall, the violation of $\ltl{G}(\neg\phi)$ signals a forthcoming disk
failure when a sufficiently used drive exhibits at least 
$27$ unstable sectors while having accumulated more than 
$20295$ head-flying hours. This condition can be interpreted as the combination of substantial disk age and emerging magnetic-surface degradation.

\paragraph{TEP.}
Consider the following extracted formula
\begin{equation*}
\phi
=
\mathrm{XMEAS}_{34} \geq 2.4156486,
\end{equation*}
subsequently added to the monitoring pool $\mathcal{P}$ as
$\ltl{G}(\neg\phi) = \ltl{G}(\mathrm{XMEAS}_{34} < 2.4156486)$.
In this dataset, \(\mathrm{XMEAS}_{34}\) represents the mole percentage of
component \(F\) in the purge gas, corresponding to stream 9 in the
simulated chemical plant. Component \(F\) is an undesired reaction
by-product; the purge stream removes undesired and non-condensable
components from the recycle loop, preventing their accumulation within
the process.
Formula $\ltl{G}(\neg\phi)$ is violated, signaling a forthcoming failure,
as soon as the concentration of component \(F\) in the purge stream
reaches or exceeds the threshold of $2.4156486\%$.
Since the purge stream is directly connected to the recycle loop, a rising \(F\) concentration can provide early warning of abnormalities before they impact reactor-feed composition, product quality, and overall plant operation.

\section{Limitations}
\label{app:limits}

Despite its strong empirical performance, our approach could be refined in two areas. First, restriction and generalization rewritings are applied only at the root of each formula. Extending them to internal nodes might enable finer-grained exploration of the formula space. 
However, in that case, the semantic direction of a rewriting would depend on the \textit{polarity} of the selected subformula: it is preserved in positive-polarity positions and reversed in negative-polarity positions. Each enclosing negation and each passage through the antecedent of an implication reverses polarity. Supporting internal rewritings would therefore require either the use of NNF or tracking polarity from the selected node to the root while preserving the formula-tree structure, increasing computational cost. Experiments are needed to determine whether the benefits justify the added complexity.

Second, numerical constants are optimized with COBYLA without directly exploiting the empirical distribution of signal values. Although derivative-free optimization is appropriate for the potentially non-smooth robustness landscape induced by \STL operators, the search could be improved using data-informed candidates based on observed signal values, quantiles, class-conditional distributions, or relevant failure and triggering points. Hybrid strategies combining informed proposals with local derivative-free refinement could improve efficiency and performance. Similar ideas could be applied to temporal bounds.

\section{Infrastructure used to run the experiments}
\label{app:machinery}

Experiments were run on three computing platforms, depending on resource availability. Each run used at most one GPU if multiples where available:
\begin{itemize}[leftmargin=*]
\item a virtual machine with 8 CPU cores and 64 GB RAM on a workstation with an NVIDIA RTX PRO 6000 GPU;
\item a virtual machine on an NVIDIA DGX workstation, with an NVIDIA H100 GPU, 16 CPU cores, and 128 GB RAM;
\item instances of the Leonardo high-performance computing system. Each instance used an NVIDIA A100 GPU, 8 CPU cores, and 128 GB RAM.
\end{itemize}

\section{Data and code availability}
\label{app:reprod}
We release all code and materials required to reproduce our experiments and apply the framework to new domains, including the implementation, tuned hyperparameters, datasets, learned formula pools, and Conda requirements. Instructions are in the \texttt{README.txt} file at:

\smallskip

\noindent \texttt{LINK:} \url{https://github.com/dslab-uniud/memetic-aaai27/}

\end{document}